\documentclass[pdflatex,sn-mathphys-num,iicol]{sn-jnl}

\usepackage{graphicx}
\usepackage{multirow}
\usepackage{amsmath,amssymb,amsfonts}
\usepackage{amsthm}
\usepackage{mathrsfs}
\usepackage[title]{appendix}
\usepackage{xcolor}
\usepackage{textcomp}
\usepackage{manyfoot}
\usepackage{booktabs}
\usepackage{algorithm}
\usepackage{algorithmicx}
\usepackage{algpseudocode}
\usepackage{listings}
\usepackage{tabularx}
\usepackage[capitalize,noabbrev]{cleveref}

\theoremstyle{thmstyleone}

\theoremstyle{thmstyletwo}

\theoremstyle{thmstylethree}

\begin{document}

\title{Reconciling Comparability and Locality: Towards Accountable Fine-Grained Image Quality Comparison}

\author[1]{\fnm{Boyun} \sur{Li}}\email{liboyun.gm@gmail.com}

\author[1]{\fnm{Zheyuan} \sur{Li}}\email{zheyuanli884886@gmail.com}

\author[2]{\fnm{Haiyu} \sur{Zhao}}\email{haiyuzhao.gm@gmail.com}

\author[2]{\fnm{Yuanbiao} \sur{Gou}}\email{gouyuanbiao@gmail.com}

\author[2]{\fnm{Xi} \sur{Peng}}\email{pengx@scu.edu.cn}

\author*[1]{\fnm{Jiantao} \sur{Zhou}}\email{jtzhou@um.edu.mo}

\affil*[1]{\orgdiv{Department of Computer and Information Science, Faculty of Science and Technology}, \orgname{University of Macau}, \orgaddress{\street{Avenida da Universidade}, \city{Taipa}, \postcode{999078}, \state{Macau}, \country{China}}}

\affil[2]{\orgdiv{College of Computer Science}, \orgname{Sichuan University}, \orgaddress{\street{No. 24 South Section 1, Yihuan Road}, \city{Chengdu}, \postcode{610065}, \state{Sichuan}, \country{China}}}

\abstract{
Recent advancements in Large Multimodal Models (LMMs)-based Image Quality Assessment (IQA) have shown promising results in benchmarking image restoration models by providing visual quality description.
However, existing LMM-based IQA paradigms fall short of simultaneously capturing two intrinsic natures of restoration benchmarking, \textit{i.e.},
i) comparability, where performance judgments are inherently relative rather than independent;
and ii) locality, where perceptual discrepancies are anchored in local regions rather than global cues.
To overcome above drawbacks, we explore a challenging problem in LMM-based IQA, \textit{i.e.}, how to establish a fine-grained IQA paradigm that can anchor comparative preferences in localized quality evidence.
To this end, we introduce AccIQA, an accountable and fine-grained IQA framework enabled by the Grounded Comparative Perception (GCP) paradigm and the Localized Degradation Discovery (LDD) strategy.
Specifically, GCP reconciles comparability and locality by anchoring holistic comparative preferences in explicit localized quality evidence.
For real restored images, LDD employs the proposed Perception-Inertia-Deviation (PID) framework to identify representative diagnostic regions, thus avoiding evidence dilution caused by spatially widespread residual degradations.
Thanks to GCP and LDD, AccIQA achieves superior alignment with human perceptual judgments and provides precise diagnostics for restoration model analysis. Our codes will be available after acceptance.
}


\maketitle

\section{Introduction}

\begin{figure}[t!]
  \vskip 0.2in
  \begin{center}
    \centerline{\includegraphics[width=\columnwidth]{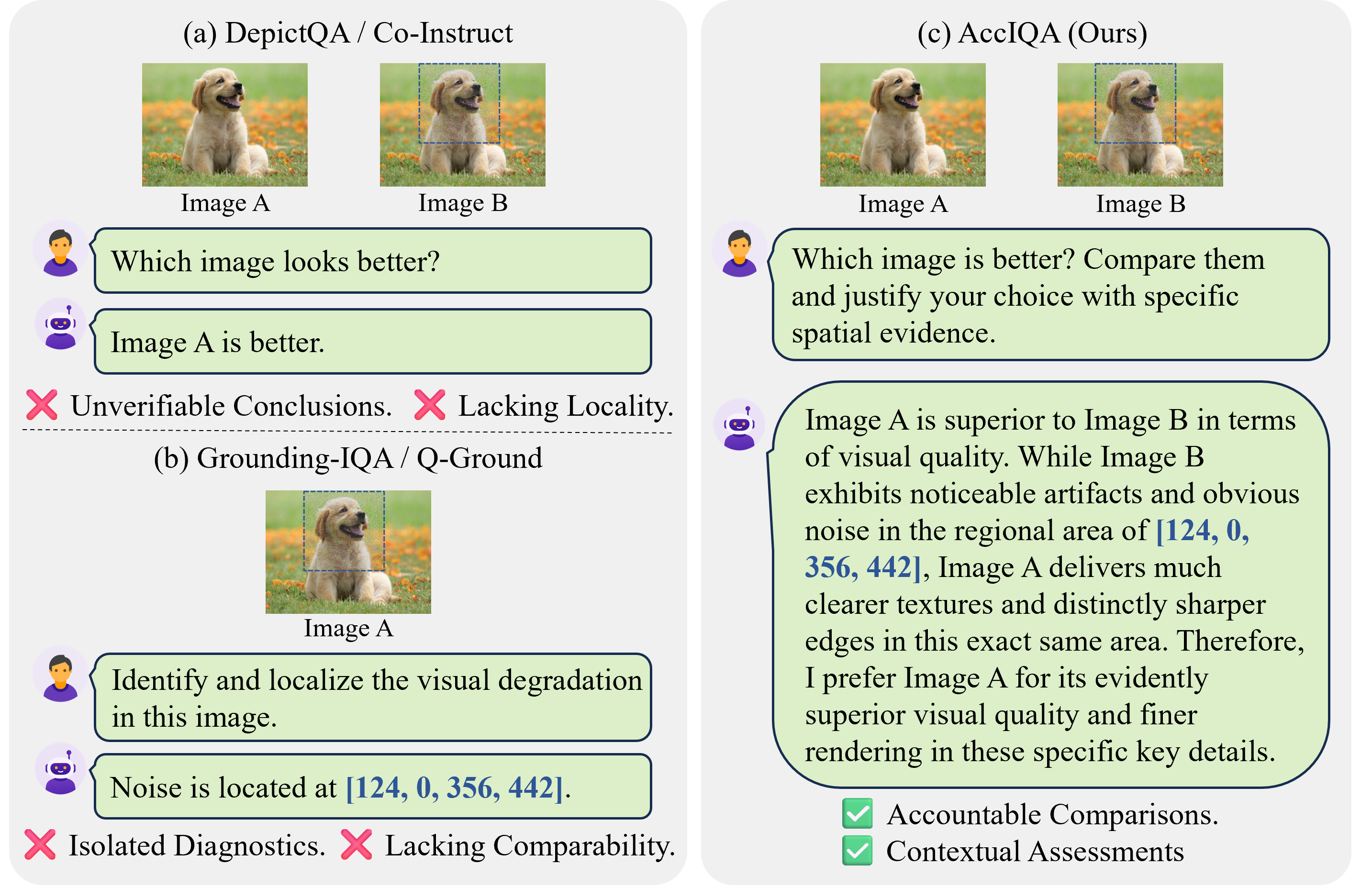}}
    \caption{Comparison between existing LMM-based IQA paradigms and our proposed AccIQA framework. (a) \textbf{Global comparative paradigms} (\textit{e.g.}, DepictQA and Co-Instruct) provide relative preferences but lack spatial grounding, resulting in unverifiable conclusions. (b) \textbf{Grounding-based paradigms} (\textit{e.g.}, Grounding-IQA and Q-Ground) localize degradations for single images but operate in isolation, leading to isolated diagnostics without the comparative context necessary for model benchmarking. (c) \textbf{AccIQA} bridges these gaps by anchoring relative preferences in localized evidence. By providing specific spatial coordinates alongside comparative narratives, AccIQA enables accountable comparisons and contextual assessments, offering precise, evidence-based insights for fine-grained image restoration analysis.}
    \label{Fig:basic_idea}
  \end{center}
\end{figure}

Image Quality Assessment (IQA) aims to evaluate image quality in alignment with human visual perception. Recently, the emergence of Large Multimodal Models (LMMs) has shifted the IQA paradigm from numerical scoring toward descriptive quality assessment. By leveraging vision-language priors, LMM-based IQA methods provide rich linguistic feedback and diagnostic insights, transcending the limitations of traditional scalar metrics~\cite{qbench,qinstruct,coinstruct,depictqa,depicqa_wild}.

As a typical application, IQA methods serve as an essential diagnostic feedback loop in practical image restoration workflows. Developers rely on these assessments to benchmark models and verify whether specific artifacts, such as residual noise or blur, are effectively mitigated or inadvertently introduced.
While LMM-based IQA methods offer explainable diagnostics compared to traditional score-based metrics, their utility is often constrained by a ``verification bottleneck''.
Since restoration improvements are typically subtle and localized, ungrounded textual descriptions compel developers to conduct exhaustive manual inspections. One must frequently zoom in on local patches to cross-reference textual description with actual visual evidence.
Consequently, to truly empower restoration benchmarking, IQA models are highly expected to transcend global narratives, providing spatially anchored evidence to justify its comparative verdicts.

Achieving such ``accountable comparison'' is inherently hindered by the decoupling of two intrinsic properties, \textit{i.e.}, comparability and locality,  in existing LMM paradigms.
Although restoration evaluation requires comparability to differentiate performance and locality to pinpoint fine-grained artifact, existing methods treat them as disjointed objectives. Specifically, existing comparative methods~\cite{coinstruct,depictqa,depicqa_wild} typically focus on global quality relations, overlooking the localized discrepancies that truly distinguish top-tier restoration models. Conversely, degradation grounding methods~\cite{groundingiqa,qground} are confined to isolated image analysis, lacking the comparative reasoning required to rank competing restoration results. Therefore, it is highly expected to develop a fine-grained image quality comparison paradigm that anchors perceptual preferences in localized diagnostic evidence, as illustrated in~\cref{Fig:basic_idea}.

To tackle above challenges, we present AccIQA, an accountable IQA framework for fine-grained restoration assessment, enabled by the Grounded Comparative Perception (GCP) paradigm and the Localized Degradation Discovery (LDD) strategy.
Specifically, GCP reconciles comparability and locality by jointly formulating single-image diagnosis and multi-image comparison around explicit degradation types and localized regions, making quality judgments traceable to spatial evidence.
LDD further leverages the proposed Perception-Inertia-Deviation (PID) framework to identify representative diagnostic regions, providing localized evidence for quality analysis and comparison, mitigating the evidence dilution caused by widespread residual degradations in real restored images.
To support model learning and real-world evaluation, we further construct the Fine-Grained Image Quality Assessment (FGIQA) dataset, comprising FGIQA-Syn for spatially explicit supervision and FGIQA-Real for practical restoration assessment.
Thanks to the cooperation of GCP, LDD and FGIQA dataset, AccIQA enjoys the following merits.
Firstly, AccIQA ensures accountability in restoration assessment via an evidence-driven paradigm, which anchors perceptual preferences in explicit localized diagnostics.
Secondly, AccIQA facilitates real-world restoration analysis by identifying representative local evidence from residual artifacts, enabling a deeper understanding of model behavior beyond holistic scores.

To summarize, the contributions and innovations of this work are as below:
\begin{itemize}
  \item We propose AccIQA, an accountable IQA framework that enables spatially verifiable quality comparisons by explicitly identifying which degradations distinguish restoration outputs and where they occur.
	\item We introduce GCP with constructed FGIQA to establish explicit correspondence between perceptual preferences and localized degradations, and develop PID-based LDD to mitigate evidence dilution by selecting representative diagnostic regions in real restoration outputs.
	\item AccIQA achieves state-of-the-art alignment with human perception across multiple benchmarks and provides precise diagnostics for fine-grained analysis of restoration models.
\end{itemize}

\begin{figure*}[!t]
  \vskip 0.2in
  \begin{center}
    \centerline{\includegraphics[width=\linewidth]{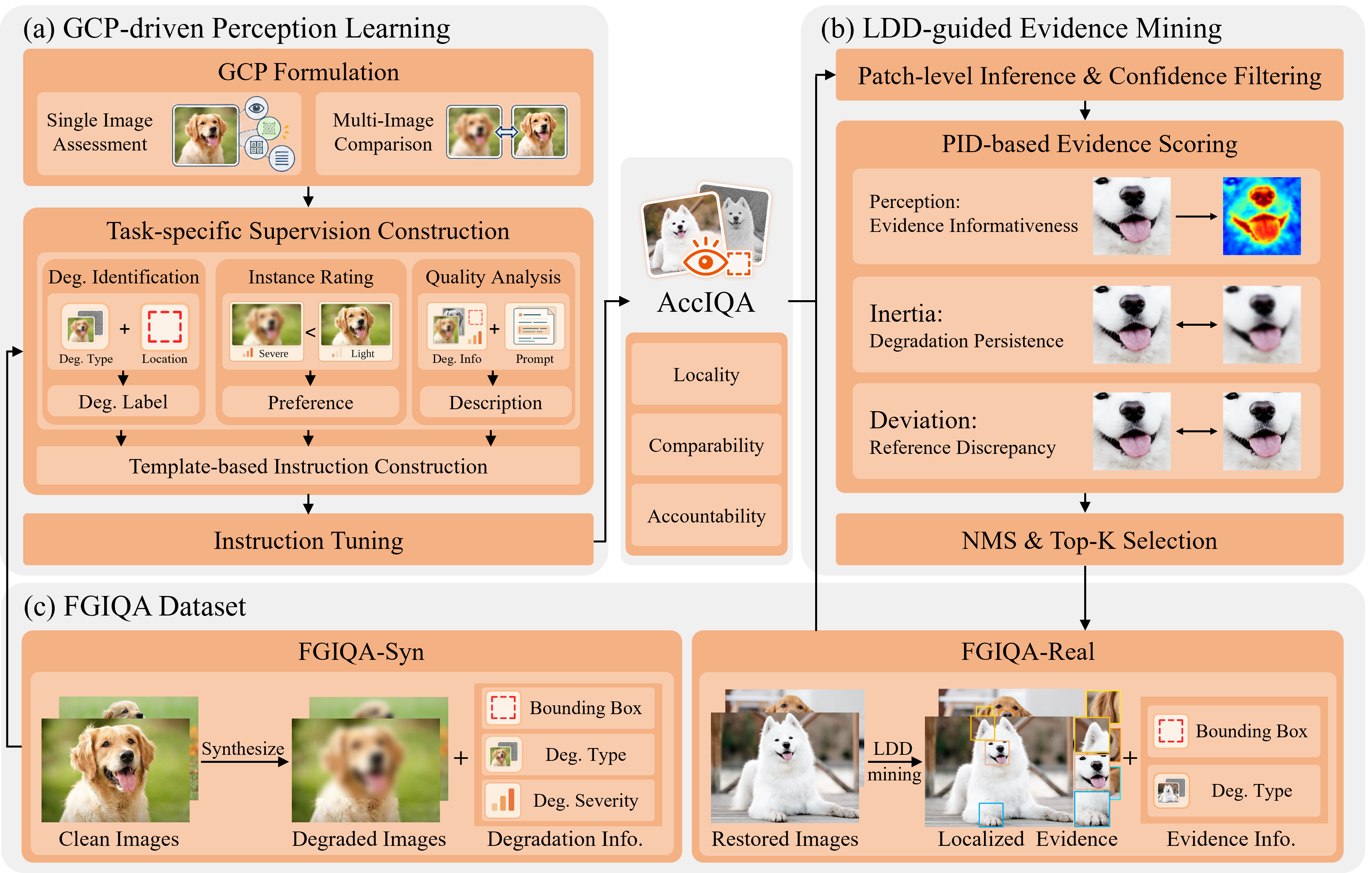}}
    \caption{
    Overview of AccIQA and the FGIQA dataset. (a) Guided by GCP task definitions, we use the degradation information provided by FGIQA-Syn to construct task-specific supervision for instruction tuning of AccIQA. (b) LDD uses the trained AccIQA to mine localized degradation evidence from real restored images in FGIQA-real through patch-level inference, confidence filtering, PID-based scoring, and NMS with top-K selection. (c) FGIQA comprises FGIQA-Syn and FGIQA-Real, where FGIQA-Syn contains synthetically degraded images with degradation type, location, and severity annotations, while FGIQA-Real pairs real restored images with localized evidence annotations mined by LDD.
    }
    \label{Fig:method_overview}
  \end{center}
\end{figure*}

\section{Related Work}
In this section, we will briefly review related works from three aspects: single-image quality assessment, multi-image quality comparison, and grounded quality assessment.

\subsection{Single-image Quality Assessment}
Traditional IQA methods primarily formulate quality assessment as a regression problem, mapping distorted images to scalar quality scores correlated with human perceptual judgments~\cite{lpips,clipiqa,metaiqa,miqa}.
Early approaches relied on hand-crafted perceptual criteria or Convolutional Neural Networks (CNNs) to predict such scores from observed images~\cite{ssim,biqa,mittal2012no}.
However, these scalar-based metrics provide limited diagnostic information, as they rarely reveal degradation types, locations and effects.
Recently, LMM-based methods have shifted the IQA paradigm from numerical scoring to descriptive quality assessment~\cite{qbench,qinstruct,depictqa, you2025teaching, zhang2025iqa_survey, q_align, depicqa_wild, huang2024aesexpert, zhang2024lmm, zhu2024adaptive, wu2024comprehensive, jia2025vqa2, duan2025finevq, zhu20242afc, gao2025deqa, wang2025harnessing}, enabling models to explain perceptual degradations in natural language.
Despite improved interpretability, these methods mainly assess images independently and thus overlook the comparative nature of restoration benchmarking, where quality is judged among different restoration results.

\subsection{Multi-Image Quality Comparison}
Beyond single-image assessment, multi-image quality comparison directly targets the comparative nature of restoration benchmarking, which aims to determine relative quality preferences among different restoration results rather than assign isolated scores~\cite{rankiqa, pieapp, chahine2024pairwise}. Recent LMM-based frameworks~\cite{coinstruct, depictqa} further extend this task from preference prediction to language-based comparison, enabling models to provide natural-language justifications for pairwise rankings.
However, these methods typically provide holistic preferences without identifying the localized degradation differences that contribute to the comparison. This limits their accountability for fine-grained restoration analysis, where relative judgments should be supported by spatially verifiable evidence.

\subsection{Grounded Quality Assessment}
While LMM-based IQA improves interpretability through natural-language descriptions, such feedback is still difficult to verify without explicit spatial evidence. To improve spatial accountability, recent grounding-oriented IQA methods introduce bounding boxes or segmentation masks to localize quality-related regions~\cite{groundingiqa,qground,srground,panda}.
However, existing methods are mainly designed for single or multi-image analysis and many of them rely on semantic-driven annotations, assuming degradations are associated with high-level objects (\textit{e.g.}, human faces), while overlooking the fact that artifacts (\textit{e.g.}, aliasing) are typically anchored in semantic-agnostic regions such as edges and textures.
In contrast, AccIQA introduces a semantic-agnostic paradigm and extends localized perception to multi-image comparison, enabling spatially verifiable restoration assessment.

\section{Method}
In this section, we first present the overall framework of AccIQA (\cref{sec:overall}). We then detail the GCP paradigm (\cref{sec:gcp}) and the LDD strategy (\cref{sec:ldd}), followed by the construction of FGIQA (\cref{sec:FGIQA}).

\subsection{Overall Framework}
\label{sec:overall}
As illustrated in~\cref{Fig:method_overview}, AccIQA supports single-image quality assessment and multi-image quality comparison through two interconnected stages: GCP-driven Perception Learning and LDD-guided Real-World Evidence Mining. The former establishes local perception and comparison capabilities through instruction tuning, while the latter uses the trained model to discover representative local evidence for assessing real restoration outputs.

\begin{table*}[t]
\centering
\caption{
Image-level degradation detection by AccIQA on real restored images.
Each entry reports the reference-based / no-reference percentage over 50 images per task and setting.
Only 10.7\% / 0.7\% of the predictions contain fine-grained localized
bounding boxes; most reference-based outputs collapse to global regions, whereas
80.0\% of the no-reference predictions are largely empty.
These results show that direct image-level inference struggles to expose localized residual degradations in real restoration results, motivating LDD for representative diagnostic region discovery.
}
\label{tab:base_real_detection}
\begin{tabular}{lcccc}
\toprule
Task
& \#Samples
& Fine-grained (\%)
& Global (\%)
& Empty (\%) \\
\midrule
Denoise
& 50
& 10.0 / 0.0
& 88.0 / 28.0
& 2.0 / 72.0 \\

Deblur
& 50
& 14.0 / 2.0
& 86.0 / 6.0
& 0.0 / 92.0 \\

SR
& 50
& 8.0 / 0.0
& 88.0 / 24.0
& 4.0 / 76.0 \\
\midrule
\textbf{Overall}
& 150
& \textbf{10.7 / 0.7}
& \textbf{87.3 / 19.3}
& \textbf{2.0 / 80.0} \\
\bottomrule
\end{tabular}
\end{table*}

\begin{table*}[t]
\centering
\caption{
Patch-level degradation detection on real restored images before and after LDD selection.
Direct patch-level inference produces 6,787 candidate boxes from 6,512 patches after confidence filtering, leading to redundant diagnostic cues. While LDD selects 446 representative boxes, showing the need for representative region selection rather than using all patch-level detections directly.
}
\label{tab:patch_level_redundancy}
\begin{tabular}{lcccc}
\toprule
Task
& \#Images
& \#Patches
& \#Candidate Boxes
& \#Selected Boxes \\
\midrule
Denoise
& 50
& 723
& 710
& 146 \\

Deblur
& 50
& 2,400
& 2,156
& 150 \\

SR
& 50
& 3,389
& 3,921
& 150 \\
\midrule
\textbf{Overall}
& \textbf{150}
& \textbf{6,512}
& \textbf{6,787}
& \textbf{446} \\
\bottomrule
\end{tabular}
\end{table*}

\textbf{GCP-driven Perception Learning.} We first introduce the Grounded Comparative Perception (GCP) paradigm, which formulates a set of fine-grained supervision tasks covering degradation identification, quality description, and comparative quality assessment. To support these tasks, we construct FGIQA-Syn with spatially explicit degradation annotations of degradation types, spatial locations, and severity levels.
These annotations support the construction of task-specific instruction–response examples under single- and multi-image settings. We combine this supervision with existing IQA and general visual-description dataset to fine-tune Qwen3-VL~\cite{Qwen3-VL} using LoRA~\cite{lora}. Through task-specific instructions, AccIQA learns to predict degradation labels and locations, describe image quality, and determine relative quality preferences.

\textbf{LDD-guided Real-World Evidence Mining.} Since residual degradations in real restored images are often subtle and spatially dispersed, evaluating the entire image directly tends to dilute the model's attention, making it difficult to pinpoint distinct visual failures as shown in~\cref{tab:base_real_detection,tab:patch_level_redundancy}. Thus, we further introduce LDD to identify representative residual degradations using the GCP-trained AccIQA. Specifically, LDD performs patch-level degradation detection, ranks candidate regions through proposed Perception-Inertia-Deviation (PID) scoring framework, and then selects representative localized evidence using NMS and Top-K selection.
The resulting degradation type–bounding box pairs are supplied to AccIQA as additional context for subsequent quality description and comparison. For multi-image comparison, LDD extracts evidence from each image, and the evidence from both images is jointly provided to the model to support its final comparative analysis.

\subsection{GCP-driven Perception Learning}
\label{sec:gcp}
In this section, we elaborate on how GCP-defined tasks are formulated into supervision signals to establish fine-grained quality perception capabilities in AccIQA. Specifically, we first formulate the tasks for single-image assessment and multi-image comparison, then construct the corresponding supervision through controlled degradation synthesis, and finally train AccIQA via instruction tuning.

\begin{figure*}[!ht]
  \vskip 0.2in
  \begin{center}
    \centerline{\includegraphics[width=\linewidth]{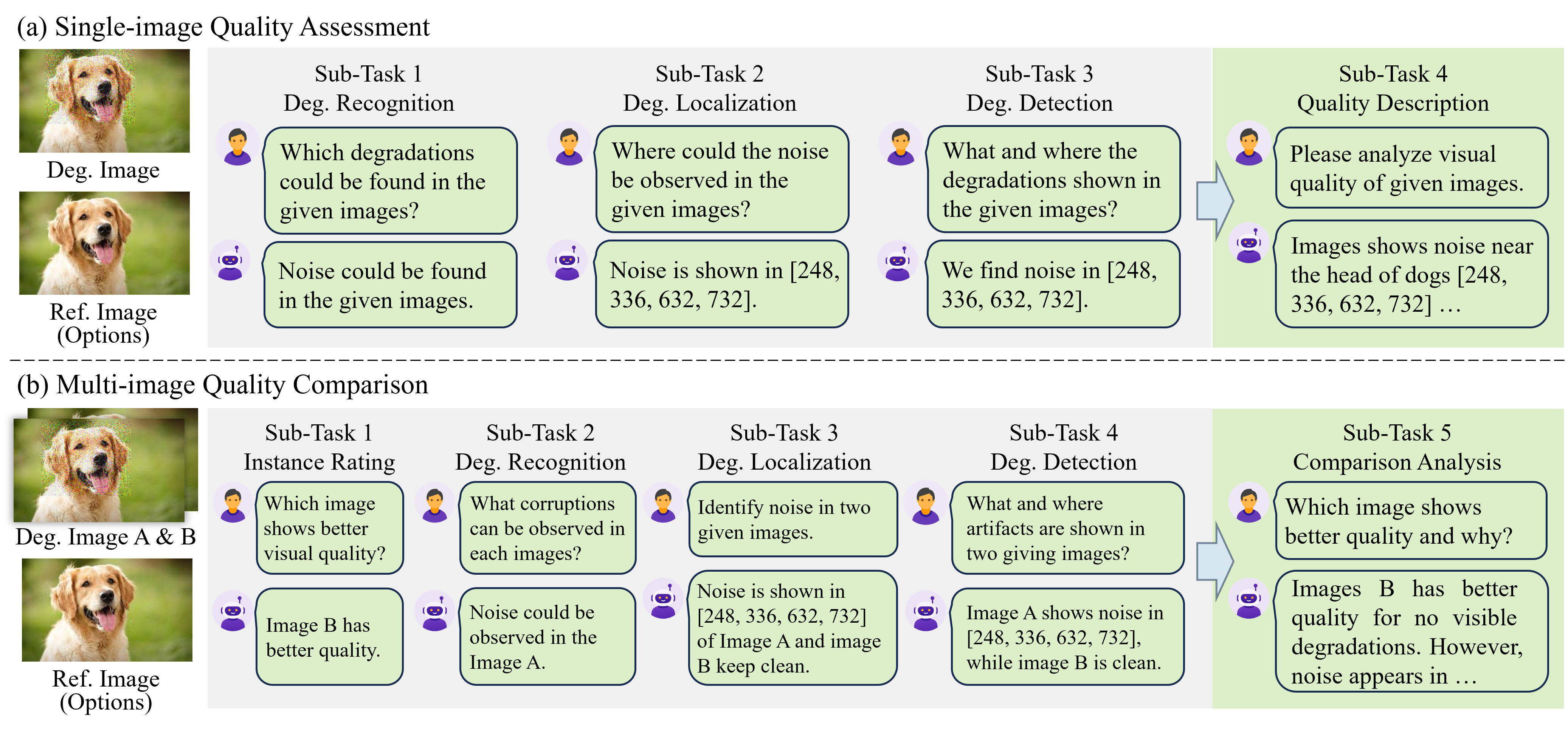}}
    \caption{
      Overview of the Grounded Comparative Perception (GCP) paradigm. (a)  In the single-image setting, GCP comprises degradation recognition, localization, detection, and quality description for fine-grained quality assessment. (b) In comparative scenarios, it anchors relative preferences in localized diagnostic evidence, enabling spatially-verifiable benchmarking of restoration results.
    }
    \label{Fig:gcp}
  \end{center}
\end{figure*}

\textbf{GCP Formulation.} As discussed in~\cref{sec:overall}, GCP defines the task space for learning fine-grained quality perception in AccIQA by grounding quality assessment with localized degradation evidence. As illustrated in \cref{Fig:gcp}, GCP consists of two primary settings: single-image assessment and multi-image comparison, both supporting full-reference and no-reference settings.

Specifically, single-image assessment requires the model to recognize, localize, and jointly reason about presented degradations. We design four sub-tasks under the single-image setting to achieve it, including i) \textit{degradation recognition} identifies presented degradation types; ii) \textit{degradation localization} predicts the spatial regions affected by a specified degradation via bounding boxes; iii) \textit{degradation detection} jointly predicts degradation types and their corresponding locations; iv) \textit{quality description} provides a detailed textual analysis covering degradation types, locations, perceptual effects, and the overall image quality.

For multi-image comparison, GCP extends fine-grained perception to comparative quality assessment, where subtle quality differences can be more effectively revealed through direct comparison rather than independent image assessment. Accordingly, we design five sub-tasks under the multi-image setting, including i) \textit{instance rating} predicts the relative quality preference between images, ii) \textit{multi-image degradation recognition} identifies different degradation types across images. iii) \textit{multi-image degradation localization} predicts bounding boxes for degraded regions in each image. iv) \textit{multi-image degradation detection} jointly predicts degradation types and locations across images. v) \textit{comparison analysis} provides a comprehensive comparative analysis of degradation types, locations, perceptual effects, and relative image quality.

In this way, GCP covers both localized degradation perception and comparative quality judgment within a common task formulation.

\textbf{Task-specific Supervision Construction.}
To instantiate the GCP-defined tasks, we construct FGIQA-Syn by synthesizing controlled degradations to clean images, as illustrated in~\cref{Fig:method_overview}(c). The degradation library comprises 12 super-categories and 35 sub-categories, each with five severity levels. Degradations are applied either globally or within up to three sampled local regions, with varying spatial extents and feathered boundaries. The resulting degraded images are associated with metadata specifying degradation types, severity levels, and affected regions.
Based on these images and metadata, we construct three forms of supervision corresponding to the branches in~\cref{Fig:method_overview}(a).
For degradation identification, degradation types and locations in metadata are converted into category labels, bounding boxes, and type-box pairs for recognition, localization, and detection, respectively.
For instance rating, we construct quality-ordered pairs from the same scene by generating a less-degraded counterpart for each degraded image. The counterpart is obtained by removing the degraded region, reducing its severity, or shrinking its affected area, and is assigned the preferred label under the assumption that weaker degradations yield better perceptual quality.
For quality analysis, we employ Qwen3-VL-32B-Instruct~\cite{Qwen3-VL} to generate quality descriptions and comparative analyses conditioned on the visual inputs and degradation metadata. An automatic verification mechanism further ensures that the generated descriptions cover the annotated degradation regions.
Then, we construct task-specific instructions from predefined query-answer templates and pair them with the corresponding degradation labels, preference labels, or diagnostic descriptions.
Together with the associated visual inputs, these instruction-response pairs form the training instances for AccIQA. Additional details on degradation synthesis, task-specific templates, and response generation are provided in~\cref{Sec:app_fgiqa}.

\textbf{Instruction Tuning.} Following the supervision construction, we organize the GCP tasks into training instances, each consisting of visual inputs, a task-specific instruction, and the corresponding target response. For full-reference (FR) assessment, the visual inputs additionally include the clean reference image, whereas no-reference (NR) assessment relies solely on the evaluated images. Specifically, we build AccIQA upon Qwen3-VL-8B-Instruct~\cite{Qwen3-VL} and adopt Low-Rank Adaptation (LoRA)~\cite{lora} for parameter-efficient fine-tuning, with adapters inserted into the query, key, value, and output projection layers. The training data combine the FGIQA-Syn with existing IQA datasets, including BAPPS~\cite{lpips}, PIPAL~\cite{pipal}, KADID~\cite{kadid}, and KADIS~\cite{depicqa_wild}, together with general visual description data from DetailDescriptionLAMM~\cite{lamm}. All tasks share the same model and are optimized using the standard autoregressive language modeling objective, where degradation labels, spatial coordinates, preference judgments, and diagnostic descriptions are learned as target text sequences. The complete training data composition and implementation details are provided in~\cref{Sec:app_training_details}.

\begin{figure*}[!t]
  \vskip 0.2in
  \begin{center}
    \centerline{\includegraphics[width=\linewidth]{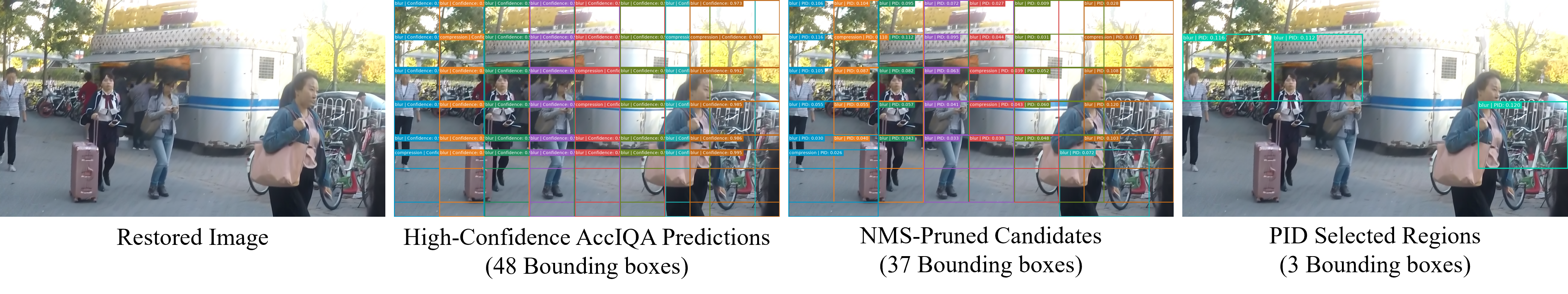}}
    \caption{
      Illustration of the evidence reduction effect in LDD. Patch-level inference initially produces a large number of high-confidence candidate boxes, which are progressively filtered by NMS and PID-based ranking to retain only a few representative degraded regions.
    }
    \label{Fig:ldd_pruned}
  \end{center}
\end{figure*}

\subsection{LDD-guided Real-World Evidence Mining}
\label{sec:ldd}
Since restoration methods rarely eliminate degradations perfectly, residual degradations in restored images are often subtle and spatially widespread, making localized diagnostic evidence less distinguishable under direct image-level assessment as shown in~\cref{tab:base_real_detection}.
A straightforward patch-level alternative is also insufficient, which is easily overwhelmed by redundant residual artifacts scattered across the image. As shown in~\cref{tab:patch_level_redundancy,Fig:ldd_pruned}, overlapping patch-level inference can produce numerous high-confidence candidate boxes with weak or spatially redundant residual evidence, making it difficult to identify the most informative regions.
To address these limitations, LDD employs the proposed Perception-Inertia-Deviation (PID) framework to rank candidate regions according to their diagnostic value and select representative localized evidence from real-world restored images, thereby mitigating evidence dilution in real restored images.

\textbf{Step 1: Patch-level Inference and Confidence Filtering.} Given a restored image $x$, we first crop it into a set of overlapping patches $\mathcal{P} = \{p_i\}$, where $p_i$ denotes the $i$-th patch.
Then, each patch is fed into AccIQA with a task-specific degradation detection instruction.
AccIQA generates a structured response containing the predicted degradation types and their corresponding bounding boxes, with coordinates normalized to [0,1000] relative to the patch. We parse these predictions and map the bounding boxes back to the original image coordinate system.
The probability of each generated response is estimated by averaging the token probabilities, which serves as the confidence score shared by all bounding boxes extracted from that response. Collectively, these predictions form the candidate bounding boxes $\widetilde{\mathcal{B}}=\{b_j\}$, where each candidate $b_j$ contains a degradation type, a bounding box, and a confidence score $C_j$.
Motivated by the confidence-accuracy trend observed in degradation recognition (see~\cref{tab:analysi_confidence}), we apply a conservative confidence threshold to filter unreliable predictions. Specifically, candidates with $C_j\geq0.95$ are retained to form the filtered candidate pool $\mathcal{B}={b_j\in\widetilde{\mathcal{B}}\mid C_j\geq0.95}$ for subsequent PID-based evidence scoring.

\textbf{Step 2: PID-based Evidence Scoring.} To identify diagnostically representative regions from filtered candidate pool $\mathcal{B}$, we assign each candidate a PID score $S_j$:
\begin{equation}
S_j =  W^{per}_j \times W^{iner}_j \times W_j^{dev},
\end{equation}
where $W^{per}_j$, $W^{iner}_j$, and $W_j^{dev}$ denote the perceptual importance, restoration inertia, and target deviation of $b_j$, respectively. Intuitively, representative evidence should be perceptually informative, insufficiently corrected by restoration, and still deviate from the desired target.

Specifically, perceptual importance $W^{per}_j$ targets high-value candidates that simultaneously exhibit high degradation confidence and rich structural textures, which is formulated as:
\begin{equation}
W^{per}_j = C_j \times E_j,
\end{equation}
where $E_j$ denotes the local information entropy within $b_j$, preventing the framework from focusing on smooth or uninformative areas.

Restoration inertia $W_j^{iner}$ aims to pinpoint stubborn residual artifacts that the restoration model fails to remove. Let $\mathcal{C}(x, b_j)$ denote the operation that extracts the region enclosed by the $j$-th candidate bounding box $b_j$ from restored image $x$.
We define the normalized regional difference between two pixel-aligned images $u$ and $v$ within region $b_j$ as
\begin{equation}
  \mathcal{D}(u, v, b_j) = \tfrac{1}{N_j}\|\mathcal{C}(u, b_j) - \mathcal{C}(v, b_j)\|_1,
\end{equation}
where $N_j$ denotes the number of pixels within $b_j$. Then, $W_j^{iner}$ is formulated as:
\begin{equation}
W_j^{iner} = \exp\!\big(-\beta \cdot \mathcal{D}(x, d, b_j)\big),
\end{equation}
where $d$ denotes the degraded counterpart of $x$. Hence, a smaller regional difference yields a larger inertia weight, highlighting insufficiently restored regions as critical diagnostic evidence for assessing restoration quality.

Target deviation $W_j^{dev}$ measures how far a restored region still deviates from the target image, so that well-restored regions receive lower weights. It is formulated as:
\begin{equation}
W_j^{dev} =
\begin{cases}
1 - \exp\!\big(-\gamma \cdot \mathcal{D}(x, g, b_j)\big), & \text{if } g \text{ exists,} \\
1, & \text{otherwise,}
\end{cases}
\end{equation}
where $g$ denotes the corresponding ground-truth of $x$. Thereby, $W_j^{dev}$ adaptively down-weights well-restored regions in full-reference scenarios, while remaining neutral in no-reference scenarios.

\textbf{Step 3: Representative Region Selection.} Given the PID score $S_j$, we first merge highly overlapping candidate regions to consolidate redundant predictions from different patches. The PID scores are then recomputed over the merged regions to reflect their updated spatial extents. Subsequently, we apply PID-guided Non-Maximum Suppression (NMS), using $S_j$ as the ranking criterion, to remove remaining spatially redundant candidates. Then, the top-$K$ regions ($K=3$ in practice) with the highest PID scores are selected as representative diagnostic evidence. Since real restoration artifacts are usually less separable than synthetic degradations, we further merge fine-grained degradation labels into four coarse categories, including blur, noise, artifacts, and photometric. The detailed category mapping is provided in the appendix. Each selected region is represented as a degradation type--bounding box pair, which constitutes the localized evidence discovered by LDD.

The discovered evidence can be further incorporated into AccIQA as localized context for different GCP tasks to evaluate real-restored images. Specifically, we aggregate degradation types for degradation recognition, extract bounding boxes for localization, and retain both for detection. For quality description, these localized evidence serve as explicit contextual cues for describing degradation effects and overall image quality. For multi-image comparison, LDD is independently applied to each image, and the resulting evidence is jointly organized to support cross-image comparative analysis.

\subsection{FGIQA Dataset}
\label{sec:FGIQA}
To support GCP training and real-world restoration assessment, we construct the Fine-Grained Image Quality Assessment (FGIQA) dataset, consisting of two complementary subsets, \text{i.e.}, FGIQA-Syn and FGIQA-Real. Specifically, FGIQA-Syn provides spatially explicit annotations and task-specific supervision for learning the fine-grained capabilities defined by GCP, while FGIQA-Real collects outputs from representative restoration models to evaluate quality assessment in practical restoration scenarios.
Different from existing IQA datasets that mainly provide image-level quality labels or holistic textual descriptions, FGIQA is designed to support fine-grained perception learning and evaluation, with explicit type-box supervision in FGIQA-Syn and real restoration outputs in FGIQA-Real.
Overall, FGIQA-Syn contains 832K training instances and 57.2K evaluation instances, while FGIQA-Real comprises 78,648 restored images across three restoration tasks.

\textbf{FGIQA-Syn.} We construct FGIQA-Syn from 140K high-quality source images selected from the clean image pool of DQ-495K~\cite{depicqa_wild}, with 112K images for training and 28K held out for evaluation to prevent source overlap.
To cover diverse degradation types and spatial distributions, we adopt a hierarchical degradation library consisting of 12 super-categories and 35 sub-categories, each with five severity levels.
For single-image synthesis, we consider both single-distortion (SD) and multi-distortion (MD) settings, leaving each image clean with a probability of 5\%. For degraded samples, we adopt sampling probabilities of 75\% and 25\% for localized and global degradations in the SD setting, and 65\%, 25\%, and 10\% for localized-only, global-only, and mixed global-local degradations in the MD setting, respectively.
For multi-distortion synthesis, we limit each region to at most two degradation categories and exclude incompatible combinations to reduce perceptual ambiguity. For localized degradation synthesis, up to three regions are randomly sampled, each occupying 15\%--40\% of the image width and height, with feathered boundaries to avoid abrupt transitions.

\begin{table*}[t]
\centering
\caption{Global degradation identification results under single- and multi-distortion settings. Accuracy is reported under the full-reference / no-reference settings, with the best results highlighted in bold.}
\label{tab:global_dist_ident}
\small
\setlength{\tabcolsep}{3.5pt}
\begin{tabular}{lcccccc}
\toprule
& \multicolumn{6}{c}{\textit{General VLMs}} \\
\cmidrule(lr){2-7}
 & mPLUG-Owl2 & LLaVA-1.6 & LLaVA-OV-1.5 & InternVL2.5 & Qwen2.5-VL & GPT-4V \\
\midrule
Single-dist.
& 10.1 / 11.6
& 14.0 / 15.3
& 23.9 / 30.4
& 18.7 / 20.3
& 33.0 / 31.8
& 46.7 / 45.2 \\
Multi-dist.
& 10.8 / 10.7
& 12.0 / 12.1
& 32.6 / 38.3
& 35.0 / 36.8
& 36.5 / 38.3
& 41.5 / 39.8 \\
\midrule
& \multicolumn{6}{c}{\textit{IQA-specific VLMs}} \\
\cmidrule(lr){2-7}
 & Q-Instruct & Co-Instruct & Q-Insight & DepictQA-W & AccIQA & \\
\midrule
Single-dist.
& -- / 15.5
& 27.2 / 34.4
& 48.4 / 49.9
& 97.7 / \textbf{94.1}
& \textbf{99.2} / 93.9
& \\
Multi-dist.
& -- / 23.9
& 30.2 / 33.3
& 43.5 / 49.6
& 91.3 / 89.3
& \textbf{94.7 / 90.3}
& \\
\bottomrule
\end{tabular}
\end{table*}

Since each synthesized degraded image retains structured metadata identifing the applied degradation types, severity levels, and spatial regions, it enables automatic generation of precise type-box annotations without manual localization. Following the GCP task definitions, these annotations are organized into instruction-response instances for single-image assessment and multi-image comparison under both full-reference (FR) and no-reference (NR) settings.
To diversify linguistic supervision, we construct 5-20 question templates per task depending on the reference setting. For degradation identification, task-specific output constraints are appended to approximately 50\% of training instances and all evaluation instances to facilitate automatic parsing.
Meanwhile, generated diagnostic descriptions are automatically verified against the degradation metadata to ensure coverage of annotated regions. The resulting FGIQA-Syn contains 224K single-image degradation identification instances, 224K multi-image degradation identification instances, 224K instance rating pairs, 80K quality description instances, and 80K comparison analysis instances, totaling 832K training instances. An additional 57.2K instances are constructed from held-out source images for evaluation. Detailed task distributions, degradation taxonomy, and instruction templates are provided in appendix.

\textbf{FGIQA-Real.} To evaluate fine-grained quality perception on real-restored images, we further construct FGIQA-Real from the outputs of representative image restoration methods. FGIQA-Real contains 26,216 restoration cases spanning super-resolution, deblurring, and denoising, with each case processed by three representative restoration models, resulting in 78,648 restored images in total. Specifically, the super-resolution subset contains 4,219 cases from DF2K~\cite{div2k,flickr2K}, Urban100, Manga109~\cite{manga109}, RealPhoto60~\cite{real60}, and RealSR~\cite{realsr}, producing 12,657 outputs using ESRGAN~\cite{esrgan}, HAT~\cite{hat}, and SwinIR~\cite{swinir}.  The deblurring subset includes 11,636 cases from the training and test splits of GoPro~\cite{gopro} and HIDE~\cite{hide}, producing 34,908 outputs using Restormer~\cite{restormer}, NAFNet~\cite{nafnet}, and MPRNet~\cite{mprnet}. The denoising subset comprises 10,361 cases from DFWB~\cite{div2k,flickr2K,waterloo,bsd}, SIDD~\cite{sidd}, Urban100, and CBSD68, producing 31,083 outputs using Restormer, MPRNet, and SwinIR. Together with their corresponding degraded inputs, these outputs are organized into same-scene groups to support both single-image diagnosis and multi-image comparison. Unlike FGIQA-Syn, which provides controlled type-box annotations, FGIQA-Real preserves the complex and spatially irregular residual artifacts produced by practical restoration models.
It therefore serves two purposes. First, it provides a large-scale evaluation gallery for examining whether LMM-based IQA models can identify, describe, and compare restoration failures beyond synthetic degradations. Second, it serves as the validation set for the proposed LDD strategy. By running LDD on these unannotated real restored results, we can evaluate whether LDD mines diagnostically meaningful failures, which is quantitatively verified via user-study and qualitative visualization in the experimental part.

\begin{table*}[th]
\centering
\caption{Fine-grained degradation identification results on FGIQA under the full-reference / no-reference setting.
Q-Ground is originally designed for five degradation types; ``5-Type'' restricts evaluation to its supported five degradation types, whereas ``Full'' evaluates the same model over the broader 12-category degradation space of FGIQA. The best results are highlighted in bold.}
\label{tab:fg_id}
\small
\setlength{\tabcolsep}{1.5pt}
\begin{tabular}{ccc cc cc cc}
\toprule
\multicolumn{2}{c}{Settings} & \multirow{2}{*}{Methods} & \multicolumn{2}{c}{Degradation Recognition} & \multicolumn{2}{c}{Degradation Localization} & \multicolumn{2}{c}{Degradation Detection} \\
\cmidrule(lr){1-2} \cmidrule(lr){4-5} \cmidrule(lr){6-7} \cmidrule(lr){8-9}

 Dist. & Img. & & Acc & Prec. & mIoU & AP$_{50}$ & AP$_{50}$ & AR \\
\midrule

\multirow{8}{*}{\begin{tabular}[c]{@{}l@{}} Single \end{tabular}}
& \multirow{5}{*}{Single}
& Qwen3-VL  & 14.0 / 10.5 & 17.1 / 12.0 & 20.3 / 16.4 & 14.2 / 6.8 & 1.5 / 0.8 & 1.8 / 1.0 \\
& & Q-Ground (5-Type) & - / 25.3 & - / 40.5 & - / 19.0 & - / 3.2 & - / 6.1 & - / 22.4 \\
& & Q-Ground (Full)  & - / 11.9 & - / 17.2 & - / 6.6  & - / 0.9 & - / 0.2 & - / 3.5 \\
& & DepictQA-WR & 56.7 / 48.7 & 70.9 / 65.3 & 23.1 / 19.4 & 18.7 / 15.4 & 3.9 / 4.4 & 10.7 / 8.9 \\
& & AccIQA & \textbf{83.5 / 67.7} & \textbf{87.2 / 81.6} & \textbf{53.7 / 45.6} & \textbf{60.0 / 48.4} & \textbf{63.8 / 48.7} & \textbf{64.5 / 51.0} \\

\cmidrule(lr){2-9}

&  \multirow{3}{*}{Multi.}
& Qwen3-VL & 12.1 / 10.6 & 12.9 / 13.7 & 6.7 / 3.3 & 0.4 / 0.2 & 0.2 / 0.2 & 1.4 / 1.5 \\
& & DepictQA-WR & 53.7 / 43.3 & 66.4 / 59.7 & 6.4 / 4.6 & 1.2 / 0.7 & 1.2 / 1.9 & 3.3 / 3.4 \\

& & AccIQA
& \textbf{80.4 / 71.3} & \textbf{84.7 / 78.8}
& \textbf{29.3 / 26.7} & \textbf{33.0 / 30.2}
& \textbf{57.4 / 49.4} & \textbf{60.9 / 54.8} \\

\midrule

\multirow{8}{*}{\begin{tabular}[c]{@{}l@{}} Multi.\end{tabular}}
& \multirow{5}{*}{Single}
& Qwen3-VL & 21.2 / 17.1 & 27.5 / 21.5 & 27.9 / 23.6 & 18.8 / 12.0 & 1.6 / 0.9 & 2.2 / 1.3 \\
& & Q-Ground (5-Type) & - / 39.5 & - / 62.3 & - / 21.2 & - / 4.6 & - / 8.8 & - / 23.4 \\
& & Q-Ground (Full)  & - / 18.1 & - / 35.6 & - / 9.1  & - / 1.6 & - / 0.3 & - / 3.1 \\
& & DepictQA-WR & 48.4 / 45.6 & 69.9 / 65.4 & 22.7 / 18.9 & 18.3 / 15.7 & 3.5 / 3.2 & 11.1 / 9.1 \\
& & AccIQA & \textbf{67.8 / 61.9} & \textbf{81.6 / 80.6} & \textbf{48.0 / 44.6} & \textbf{52.3 / 48.0} & \textbf{47.5 / 41.5} & \textbf{58.1 / 50.1} \\

\cmidrule(lr){2-9}
& \multirow{3}{*}{Multi.}
& Qwen3-VL  & 11.1 / 9.7 & 19.7 / 20.7 & 11.4 / 6.8 & 0.7 / 0.4 & 0.3 / 0.2 & 1.3 / 1.1 \\
& & DepictQA-WR & 40.9 / 38.1 & 69.7 / 64.5 & 4.9 / 3.6 & 0.9 / 0.7 & 1.3 / 1.3 & 3.1 / 2.6 \\
& & AccIQA
& \textbf{65.4 / 62.0} & \textbf{81.1 / 79.9}
& \textbf{25.8 / 25.0} & \textbf{28.3 / 27.1}
& \textbf{33.2 / 30.6} & \textbf{39.4 / 36.9} \\
\bottomrule
\end{tabular}
\end{table*}

\begin{figure*}[t!]
  \vskip 0.2in
  \begin{center}
    \centerline{\includegraphics[width=\linewidth]{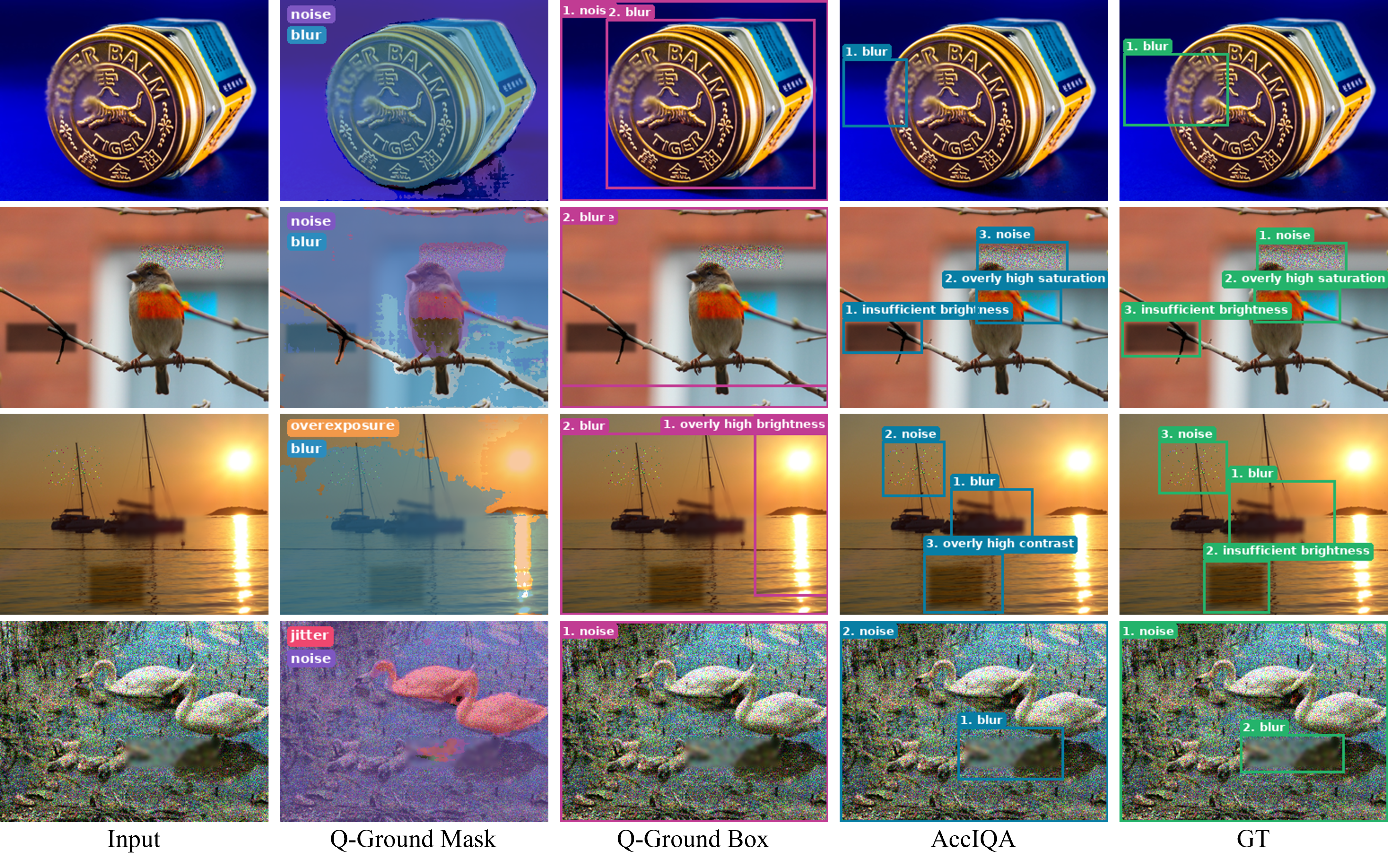}}
    \caption{
      Qualitative comparison of fine-grained degradation identification on FGIQA. Bounding boxes of Q-Ground are additionally derived from its predicted masks to facilitate comparison with the box annotations in FGIQA. Q-Ground is restricted to its five predefined degradation types and tends to produce coarse or incomplete predictions in more complex cases, particularly when multiple degradations coexist. In contrast, AccIQA more accurately identifies both degradation types and their spatial regions.
    }
    \label{Fig:qground_comp}
  \end{center}
\end{figure*}

\section{Experiments}
In this section, we will evaluate AccIQA across three core capabilities, \textit{i.e.}, degradation identification, comparative assessment, and quality description. Then, extensive analysis studies are conducted to verify the design rationality of GCP and LDD.

\begin{table*}[th]
\centering
\caption{Instance rating results on multiple benchmarks in the full-reference / no-reference setting with the accuracy metric.
The best results are shown in bold.}
\label{tab:instant_rating}
\footnotesize
\setlength{\tabcolsep}{1.8pt}
\begin{tabular}{c | l | ccc | ccc |c}
\toprule
\multicolumn{2}{c|}{Methods} & BAPPS$^\text{test}$ & KADID$^\text{test}$ & PIPAL$^\text{test}$ & TID2013 & LIVE-MD & MDID2013 & Mean \\
\midrule

\multirow{4}{*}{\begin{tabular}[c]{c} Full-reference\\ Score-based IQA\end{tabular}}
& PSNR  & 68.9 & 78.7 & 80.9 & 85.0 & 89.7 & 78.0 & 80.2 \\
& SSIM  & 69.7 & 77.1 & 82.6 & 78.7 & 88.1 & 76.8 & 78.8 \\
& LPIPS & 79.4 & 79.7 & 84.2 & 86.6 & 91.3 & 85.4 & 84.4 \\
& DISTS & 79.7 & 85.8 & 84.6 & 87.0 & 93.1 & 88.5 & 86.5 \\
\midrule

\multirow{4}{*}{\begin{tabular}[c]{c}No-reference\\ Score-based IQA\end{tabular}}
& NIQE   & 49.9 & 66.9 & 59.7 & 65.0 & 86.9 & 82.2 & 68.4 \\
& CLIP-IQA & 59.7 & 75.8 & 72.6 & 85.8 & 65.8 & 47.0 & 67.8 \\
& MUSIQ  & 59.2 & 76.1 & 77.8 & 80.1 & 87.2 & 81.1 & 76.9 \\
& MANIQA & 54.9 & 68.4 & 79.2 & 77.3 & 75.4 & 63.5 & 69.8 \\
\midrule

\multirow{6}{*}{General VLM}
& mPLUG-Owl2 & 50.1 / 50.1 & 50.6 / 50.8 & 49.6 / 49.6 & 48.6 / 48.5 & 49.9 / 50.1 & 50.6 / 50.5 & 49.9 / 49.9 \\
& LLaVA-1.6  & 54.1 / 56.2 & 50.4 / 51.9 & 52.0 / 52.6 & 54.2 / 57.0 & 54.4 / 56.5 & 54.3 / 53.1 & 53.2 / 54.6 \\
& LLaVA-OV-1.5 & 50.0 / 49.7 & 50.1 / 51.4 & 50.2 / 49.6 & 51.9 / 49.8 & 51.3 / 47.8 & 50.3 / 52.3 & 50.6 / 50.1 \\
& InternVL2.5 & 50.5 / 62.8 & 50.2 / 75.5 & 50.3 / 67.0 & 52.4 / 83.9 & 52.0 / 73.0 & 49.4 / 73.2 & 50.8 / 72.6 \\
& Qwen2.5-VL & 49.6 / 55.3 & 55.8 / 76.2 & 56.7 / 67.9 & 61.9 / 83.3 & 54.5 / 64.3 & 50.8 / 55.6 & 54.9 / 67.1 \\
& GPT-4V & 70.3 / 63.2 & 83.2 / 81.5 & 78.5 / 78.2 & 84.4 / 88.1 & 79.6 / 72.7 & 70.6 / 67.6 & 77.8 / 75.2 \\
\midrule

\multirow{6}{*}{IQA-specific VLM}
& Q-Instruct & -- / 41.6 & -- / 81.7 & -- / 74.6 & -- / 88.8 & -- / 73.1 & -- / 48.5 & -- / 68.1 \\
& Co-Instruct & 49.8 / 50.7 & 52.0 / 82.4 & 50.6 / 72.5 & 59.3 / 85.0 & 50.0 / 70.3 & 50.0 / 58.0 & 52.0 / 69.8 \\
& Q-Insight & 49.9 / 50.8 & 51.1 / 85.0 & 63.4 / 68.6 & 54.2 / 90.8 & 48.9 / 50.7 & 55.8 / 58.0 & 53.9 / 67.3 \\
& DepictQA-W
& 84.7 / 82.4 & 93.6 / 93.1 & 90.5 / 90.0 & 96.9 / 96.4
& 92.1 / 91.8
& \textbf{90.0 / 89.6}
& 91.3 / 90.6 \\

& \textbf{AccIQA}
& \textbf{86.6 / 83.3}
& \textbf{95.5 / 94.4}
& \textbf{92.5 / 91.4}

& \textbf{98.3 / 97.8}
& \textbf{94.0 / 93.1}
& 88.8 / 85.3

& \textbf{92.6 / 90.9} \\

\bottomrule
\end{tabular}
\end{table*}

\begin{table*}[th]
\centering
\caption{Results of quality score regression with SRCC / PLCC metrics in full-reference and no-reference settings. The best results are highlighted in bold.}
\label{tab:srcc_plcc}
\begin{tabular}{l|l|ccc}
\toprule
Setting & Methods
& KADID$_\text{test}$
& TID2013
& CSIQ \\
\midrule

\multirow{5}{*}{Full-ref.}
& SSIM
& 0.750 / 0.751
& 0.746 / 0.802
& 0.861 / 0.857 \\
& FSIM
& 0.855 / 0.857
& 0.841 / 0.875
& 0.937 / 0.937 \\
& LPIPS
& 0.799 / 0.803
& 0.798 / 0.851
& 0.905 / 0.926 \\
& DepictQA-W
& 0.938 / 0.943
& 0.852 / 0.886
& 0.934 / 0.949 \\

& AccIQA
& \textbf{0.962 / 0.964}
& \textbf{0.918 / 0.925}
& \textbf{0.958 / 0.973} \\

\midrule

\multirow{6}{*}{No-ref.}
& NIQE
& 0.430 / 0.499
& 0.315 / 0.413
& 0.660 / 0.747 \\
& CLIPIQA
& 0.644 / 0.653
& 0.616 / 0.690
& 0.761 / 0.798 \\
& MUSIQ
& 0.650 / 0.668
& 0.578 / 0.693
& 0.755 / 0.811 \\
& MANIQA
& 0.482 / 0.527
& 0.472 / 0.603
& 0.701 / 0.714 \\
& DepictQA-W
& 0.937 / 0.941
& 0.847 / 0.866
& \textbf{0.912} / 0.938 \\

& AccIQA
& \textbf{0.955 / 0.959}
& \textbf{0.898 / 0.913}
& \textbf{0.912 / 0.954} \\

\bottomrule
\end{tabular}
\end{table*}

\begin{table}[!t]
\centering
\caption{Pairwise comparison accuracy (\%) on real restoration outputs across
deblurring, denoising, and super-resolution tasks under full- and
no-reference settings. The best results in each setting are shown in bold.}
\label{tab:real_instance_accuracy}
\footnotesize
\setlength{\tabcolsep}{3pt}
\renewcommand{\arraystretch}{1.05}
\begin{tabular}{c | l | cccc}
\toprule
\textbf{Setting} & \textbf{Methods} &
\textbf{Deblur} & \textbf{Denoise} & \textbf{SR} & \textbf{Overall} \\
\midrule

\multirow{7}{*}{Full-ref.}
& PSNR        & 72.4 & 69.8 & 70.3 & 70.6 \\
& SSIM        & 72.4 & 74.4 & 70.3 & 72.5 \\
& LPIPS       & 72.4 & 67.4 & 67.6 & 68.8 \\
& DISTS       & \textbf{82.8} & 58.1 & 59.5 & 65.1 \\
& Co-Instruct & 51.7 & 37.2 & 40.5 & 42.2 \\
& DepictQA-W    & 51.7 & 55.8 & \textbf{75.7} & 61.5 \\
& AccIQA      & \textbf{82.8} & \textbf{76.7} & 73.0 & \textbf{77.1} \\
\midrule

\multirow{7}{*}{No-ref.}
& NIQE        & 72.4 & 39.5 & 48.6 & 51.4 \\
& CLIP-IQA    & 69.0 & 55.8 & 59.5 & 60.6 \\
& MUSIQ       & 65.5 & 48.8 & 62.2 & 57.8 \\
& MANIQA      & 69.0 & 58.1 & 62.2 & 62.4 \\
& Co-Instruct & 51.7 & 48.8 & 62.2 & 54.1 \\
& DepictQA-W   & 58.6 & 55.8 & \textbf{75.7} & 63.3 \\
& AccIQA      & \textbf{79.3} & \textbf{60.5} & 64.9 & \textbf{67.0} \\

\bottomrule
\end{tabular}
\end{table}

\begin{table*}[!t]
\centering
\caption{Quality description and comparison analysis results with the LMM Score evaluated by Llama 3.3 70B Instruct under the full-reference / no-reference settings. Global and Fine-grained denote image-level and localized degradations, respectively. Scores are reported on a 0-100 scale, with the best results under each setting highlighted in bold.}
\label{tab:quality_description_llama}
\small
\begin{tabular}{clcccc}
\toprule
\multirow{2}{*}{\textbf{Setting}} & \multirow{2}{*}{\textbf{Method}} & \multicolumn{2}{c}{\textbf{Quality Description}} & \multicolumn{2}{c}{\textbf{Comparison Analysis}} \\
\cmidrule(lr){3-4} \cmidrule(lr){5-6}
 & & \textbf{Single-dist.} & \textbf{Multi-dist.} & \textbf{Single-dist.} & \textbf{Multi-dist.} \\
\midrule
\multirow{6}{*}{Global} & Qwen3-VL & 57.8 / 51.9 & 65.2 / 60.1 & 48.0 / 45.5 & 48.0 / 47.8 \\
 & Q-Ground & - / 35.5 & - / 40.6 & - & - \\
 & Q-Instruct & - / 37.4 & - / 44.6 & - & - \\
 & Co-Instruct & 16.0 / 38.0 & 14.0 / 42.4 & 24.2 / 37.5 & 23.2 / 39.0 \\
 & DepictQA-WR & 65.5 / 58.9 & 61.6 / 58.9 & 66.3 / 64.9 & 59.6 / 59.8 \\
 & AccIQA & \textbf{77.2} / \textbf{71.8} & \textbf{74.4} / \textbf{71.4} & \textbf{73.1} / \textbf{69.0} & \textbf{68.9} / \textbf{68.0} \\
\midrule
\multirow{6}{*}{Fine-grained} & Qwen3-VL & 40.0 / 38.7 & 41.8 / 43.6 & 24.5 / 24.2 & 36.9 / 40.2 \\
 & Q-Ground & - / 28.8 & - / 26.0 & - & - \\
 & Q-Instruct & - / 30.8 & - / 27.8 & - & - \\
 & Co-Instruct & 21.3 / 30.6 & 19.1 / 28.9 & 15.1 / 24.6 & 17.2 / 30.4 \\
 & DepictQA-WR & 52.0 / 46.5 & 51.0 / 42.0 & 38.1 / 37.3 & 33.5 / 28.5 \\
 & AccIQA & \textbf{72.1} / \textbf{64.7} & \textbf{74.0} / \textbf{67.4} & \textbf{58.2} / \textbf{54.6} & \textbf{61.7} / \textbf{61.3} \\
\bottomrule
\end{tabular}
\end{table*}

\begin{table*}[!t]
\centering
\caption{Quality description and comparison analysis results with the LMM Score evaluated by Qwen3-VL under full-reference / no-reference settings. Global and Fine-grained denote image-level and localized degradations, respectively. Scores are reported on a 0-100 scale, with the best results under each setting highlighted in bold.}
\label{tab:quality_description}
\small
\begin{tabular}{c  l  cccc}
\toprule
\multirow{2}{*}{\textbf{Setting}}
& \multirow{2}{*}{\textbf{Method}}
& \multicolumn{2}{c}{\textbf{Quality Description}}
& \multicolumn{2}{c}{\textbf{Comparison Analysis}} \\
\cmidrule(lr){3-4} \cmidrule(lr){5-6}
&
& \textbf{Single-dist.} & \textbf{Multi-dist.}
& \textbf{Single-dist.} & \textbf{Multi-dist.} \\
\midrule

\multirow{6}{*}{Global}
& Qwen3-VL
& 52.0 / 51.3 & 59.8 / 58.5
& 51.2 / 50.3 & 54.3 / 52.6 \\

& Q-Ground
& - / 35.2 & - / 42.6
& - & - \\

& Q-Instruct
& - / 37.3 & - / 43.7
& - & - \\

& Co-Instruct
& 44.7 / 47.2 & 46.9 / 49.2
& 41.2 / 45.3 & 39.7 / 46.4 \\

& DepictQA-WR
& 63.4 / 56.7 & 62.8 / 58.4
& 70.3 / 68.3 & 61.9 / 62.8 \\

& AccIQA
& \textbf{76.5 / 70.8} & \textbf{75.7 / 72.7}
& \textbf{78.7 / 73.6} & \textbf{73.4 / 70.6} \\

\midrule

\multirow{6}{*}{Fine-grained}
& Qwen3-VL
& 41.7 / 39.6 & 45.7 / 42.4
& 29.1 / 29.8 & 36.9 / 40.8 \\

& Q-Ground
& - / 19.6 & - / 20.2
& - & - \\

& Q-Instruct
& - / 23.5 & - / 24.0
& - & - \\

& Co-Instruct
& 18.1 / 24.8 & 18.3 / 27.1
& 18.5 / 29.8 & 19.3 / 32.6 \\

& DepictQA-WR
& 51.2 / 44.5 & 48.4 / 38.8
& 43.4 / 41.8 & 38.4 / 34.3 \\

& AccIQA
& \textbf{69.9 / 61.9} & \textbf{70.3 / 65.0}
& \textbf{52.7 / 49.5} & \textbf{54.2 / 54.3} \\

\bottomrule
\end{tabular}
\end{table*}

\subsection{Evaluation of Degradation Identification}
\textbf{Datasets:} We evaluate degradation identification on the test splits of DQ-495K~\cite{depicqa_wild} and FGIQA-Syn, which assess global and fine-grained degradation perception, respectively.

\textbf{Baselines:} We compare AccIQA against two categories of state-of-the-art multimodal models. The first includes six representative general-purpose LMMs, including mPLUG-Owl2~\cite{mplug}, LLaVA-1.6~\cite{llavanext}, LLaVA-OV-1.5~\cite{llavaov}, InternVL2.5~\cite{internVL}, Qwen2.5-VL~\cite{Qwen25}, GPT-4V~\cite{gpt4v}. The second includes five IQA-specific LMMs, including Q-Instruct~\cite{qinstruct}, Co-Instruct~\cite{coinstruct}, Q-Insight~\cite{qinsight}, Q-Ground~\cite{qground} , and DepictQA-Wild~\cite{depicqa_wild}, which are explicitly fine-tuned for quality assessment tasks.
Most existing IQA-specific LMMs are not originally trained for fine-grained degradation identification. To provide a stronger task-adapted comparison, we therefore fine-tune DepictQA-Wild on FGIQA. For convenience, we denote the original DepictQA-Wild as DepictQA-W and its retrained version as DepictQA-WR. For evaluation settings already covered by DepictQA-W, we directly report its original results; otherwise, we use DepictQA-WR for comparison. In contrast, Q-Ground natively supports degradation grounding and is directly evaluated using its released model. Since its original taxonomy covers only five degradation types, we report results both on the corresponding 5-Type subset and on the full FGIQA degradation space. Grounding-IQA is not included because the code and model resources required for reproducible evaluation have not been released.

\textbf{Metrics:} For global degradations, we follow~\cite{depicqa_wild} and utilize accuracy to evaluate performance across both single- and multi-distortion settings. For fine-grained evaluation, we use accuracy and precision for degradation recognition, mean Intersection over Union (mIoU), AP$_{50}$ for localization, AP$_{50}$ and AR for degradation detection.

\textbf{Results:} For global degradation, as shown in~\cref{tab:global_dist_ident}, AccIQA outperforms other baselines in almost all quantitative comparisons. For instance, AccIQA achieves 94.7\% under full-reference multi-distortion evaluation, which surpasses DepictQA by 3.4 percentage points in terms of accuracy. For fine-grained cases, AccIQA also shows clear advantages on fine-grained identification in~\cref{tab:fg_id}.
Notably, Q-Ground performs substantially better on its supported 5-Type subset than over the full FGIQA degradation space, reflecting its limited degradation coverage. In contrast, AccIQA maintains strong performance across recognition, localization, and detection over the broader FGIQA taxonomy.
Qualitative comparisons in~\cref{Fig:qground_comp} further demonstrate the advantage of AccIQA in multi-degradation cases. While Q-Ground performs grounding within its predefined five-type degradation space, it misses or coarsely localizes coexisting degradations. AccIQA provides more complete type and spatial predictions that better correspond to the ground-truth annotations.

\begin{table*}[t]
\centering
\caption{Ablation study on the effects of backbone and training set.
By comparing DepictQA and Qwen3-VL trained with either the original data or our FGIQA dataset, this table evaluates how model capacity and fine-grained supervision contribute to fine-grained perceptual capabilities.
All metrics are reported in full-reference / no-reference settings, and the best results are highlighted in bold.
}
\label{tab:analysi_backbone}
\footnotesize
\setlength{\tabcolsep}{1.4pt}
\begin{tabular}{llcccccccc}
\toprule
\multirow{2}{*}{Backbone} & \multirow{2}{*}{Training Set} & \multicolumn{3}{c}{Degradation Identification} & \multicolumn{2}{c}{Quality Description} & \multicolumn{3}{c}{Instance Rating}  \\
\cmidrule(lr){3-5} \cmidrule(lr){6-7} \cmidrule(lr){8-10}

& & DR-Acc & DL-mIoU & DD-AP$_{50}$ & Single Dist. & Multi-Dist. & BAPPS & KADID & PIPAL \\
\midrule
DepictQA-W & Original

& 30.9  / 27.3
& 11.9 / 10.4
& 0.6 / 0.2

& 36.9 / 35.5
& 37.8 / 35.0

& 84.7 / 82.4
& 93.6 / 93.1
& 90.5 / 90.0 \\

DepictQA-W & FGIQA

& 56.7 / 48.7
& 23.1 / 19.4
& 3.9 / 4.4

& 51.2 / 44.5
& 48.4 / 38.8

& 84.8 / 82.4
& 93.7 / 93.0
& 91.1 / 90.7 \\

Qwen3-VL & Original

& 14.0 / 10.5
& 20.3 / 16.4
& 1.5 / 0.8

& 41.7 / 39.6
& 45.7 / 42.4

& 67.6 / 59.7
& 68.5 / 67.1
& 73.5 / 67.8 \\

Qwen3-VL & FGIQA

& \textbf{83.5 / 67.7}
& \textbf{53.7 / 45.6}
& \textbf{63.8 / 48.7}

& \textbf{69.9 / 61.9}
& \textbf{70.3 / 65.0}

& \textbf{86.6 / 83.3}
& \textbf{95.5 / 94.4}
& \textbf{92.5 / 91.4}\\

\bottomrule
\end{tabular}
\end{table*}

\begin{table}[!t]
\centering
\caption{Evaluation of accountable quality judgments on 200 controlled image pairs from FGIQA-Syn. All results are reported in percentages under FR / NR settings. Loc.@0.5 denotes the localization hit rate at $\mathrm{IoU} \geq 0.5$. ``-'' indicates that the model produces no bounding boxes. The best results are highlighted in bold.}
\label{tab:preference_evidence}
\footnotesize
\setlength{\tabcolsep}{2pt}
\renewcommand{\arraystretch}{1.08}
\begin{tabular*}{\columnwidth}{@{\extracolsep{\fill}}lccc@{}}
\toprule
\textbf{Method} & \textbf{Preference} & \textbf{Loc.@0.5} & \textbf{Reason} \\
\midrule
Co-Instruct & 45.5 / 49.5 & - & 3.5 / 4.5 \\
Qwen3-VL-8B & 26.0 / 27.5 & - & 19.0 / 17.0 \\
DepictQA-W & 58.0 / 60.0 & - & 37.0 / 34.0 \\
DepictQA-WR & 73.0 / 74.0 & 14.5 / 10.0 & 62.5 / 59.5 \\
\midrule
AccIQA & \textbf{89.5 / 84.0} & \textbf{86.5 / 79.0} & \textbf{84.5 / 77.5} \\
\bottomrule
\end{tabular*}
\end{table}
\subsection{Evaluation of Comparative Assessment}
We further evaluate AccIQA on comparative cases to measure model's alignment with human perceptual preferences.

\textbf{Datasets:} We conduct extensive experiments on seven widely recognized benchmarks, including BAPPS~\cite{lpips}, KADID~\cite{kadid}, PIPAL~\cite{pipal}, TID2013~\cite{tid2013}, LIVE-MD~\cite{livemd}, MDID2013~\cite{mdid}, and CSIQ~\cite{csiq}. Following the evaluation protocol of~\cite{depicqa_wild}, the first six benchmarks are used to evaluate preference accuracy, while KADID, TID2013, and CSIQ are used to measure score-level consistency with human opinion scores via SRCC and PLCC.

\textbf{Baselines:} We compare AccIQA against a broad range of baselines, including eight traditional score-based metrics (\textit{e.g.}, PSNR, SSIM~\cite{ssim}, LPIPS~\cite{lpips}, DISTS~\cite{dists}, NIQE~\cite{niqe}, CLIP-IQA~\cite{clipiqa}, MUSIQ~\cite{musiq}, MANIQA~\cite{maniqa}), six General LMMs (\textit{e.g.}, mPLUG-Owl2~\cite{mplug}, LLaVA-1.6~\cite{llavanext}, LLaVA-OV-1.5~\cite{llavaov}, InternVL2.5~\cite{internVL}, Qwen2.5-VL~\cite{Qwen25}, GPT-4V~\cite{gpt4v}), and four IQA-specific LMMs (\textit{e.g.}, Q-Instruct~\cite{qinstruct}, Co-Instruct~\cite{coinstruct}, Q-Insight~\cite{qinsight}, DepictQA-Wild~\cite{depicqa_wild}).

\textbf{Metrics:} For instance rating, we use accuracy to measure the consistency between model-predicted preferences and human subjective labels. For the quality score regression task, we adopt Spearman's Rank Correlation Coefficient (SRCC) and Pearson Linear Correlation Coefficient (PLCC) to quantify the monotonicity and linearity of the predicted quality scores against ground-truth human opinion scores, respectively.

\textbf{Results:} As summarized in~\cref{tab:instant_rating}, AccIQA outperforms other baselines in the instance rating task, achieving a mean accuracy of 92.6\% and 90.9\% in full- and no-reference settings, respectively. It surpasses the previous state-of-the-art method (DepictQA-Wild) by 1.3 and 0.3 in terms of accuracy. Regarding the quality score regression task in~\cref{tab:srcc_plcc}, AccIQA also surpasses baselines in terms of SRCC and PLCC, indicating its superiority on image quality comparisons. To evaluate on pairwise comparison under real restoration scenarios, we manually annotate 109 image pairs covering deblurring, denoising, and super-resolution. As shown in~\cref{tab:real_instance_accuracy}, AccIQA achieves the best overall accuracy in both full-reference and no-reference settings, reaching 77.1\% and 67.0\%, respectively. In the full-reference setting, it exceeds the strongest baseline by 4.6\%, demonstrating that AccIQA provides more reliable comparative judgments for real restoration outputs.

\subsection{Evaluation of Quality Description}
\textbf{Datasets:} We evaluate the descriptive capabilities of AccIQA on the test splits of KADIS-700K and our FGIQA. KADIS-700K focuses on global degradation descriptions, while FGIQA targets fine-grained localized degradations. Each benchmark contains 600 test cases, comprising 300 single-image assessment cases and 300 pairwise comparison cases. For each task, 200 cases involve a single degradation, while 100 contain multiple degradations. Every case is evaluated under both full-reference and no-reference settings, resulting in 1,200 evaluation instances per benchmark and 2,400 instances in total.

\textbf{Baselines:} We compare AccIQA with Qwen3-VL, Q-Instruct, Co-Instruct, and DepictQA. Q-Instruct is originally designed for single-image no-reference quality description and is therefore evaluated only under this setting. Notably, Co-Instruct supports multi-image inputs and is therefore evaluated under both FR and NR settings, although its original training is not specifically designed for reference-based IQA.

\textbf{Metrics:} Following~\cite{depicqa_wild,groundingiqa}, we adopt the LMM Score metric to assess the quality of generated diagnostic descriptions. Specifically, we employ two independent evaluators, \textit{i.e.}, Qwen3-VL~\cite{Qwen3-VL} and Llama 3.3 70B Instruct~\cite{llama33}, to assign holistic scores based on accuracy, logical consistency, and granularity. The raw scores range from 0 to 10 and are multiplied by 10 to report results on a 0-100 scale for easier comparison.

\textbf{Results:} As shown in~\cref{tab:quality_description_llama,tab:quality_description}, AccIQA consistently achieves the highest scores across all settings under both evaluators. Notably, its advantage is particularly evident in fine-grained scenarios, demonstrating its effectiveness in describing localized degradations and providing evidence-grounded comparative analysis. The consistent results across different evaluators further support the robustness of our findings.

\begin{table*}[!t]
\centering
\caption{
Ablation study of the GCP subtask composition under single-image setting.
All metrics are reported in full-reference / no-reference setting, and the best results are highlighted in bold.
}
\label{tab:gcp_task_ablation}
\footnotesize
\setlength{\tabcolsep}{1.3pt}

\begin{tabular}{l cccc cccc}
\toprule
\multirow{2}{*}{GCP Subtasks}
& \multicolumn{4}{c}{Single Distortion}
& \multicolumn{4}{c}{Multiple Distortion} \\
\cmidrule(lr){2-5}
\cmidrule(lr){6-9}
& DR Acc. & DL mIoU & DD AP$_{50}$ & LMM Score
& DR Acc. & DL mIoU & DD AP$_{50}$ & LMM Score \\
\midrule
Desc.
& 23.6 / 15.4 & 20.0 / 12.9 & 0.2 / 0.6 & 66.9 / 58.6
& 32.9 / 23.9 & 14.6 / 13.0 & 0.0 / 0.7 & 67.7 / 61.4 \\

DR + DL + Desc.
& 81.3 / 66.3 & 50.9 / 43.5 & 1.7 / 1.3 & \textbf{70.5} / 60.6
& 66.1 / 60.5 & 46.3 / 42.7 & 0.3 / 0.8 & 67.7 / 64.6 \\

DD + Desc.
& 67.0 / 56.5 & 10.2 / 7.1 & 60.2 / 47.3 & 69.4 / 60.8
& 65.4 / 61.5 & 14.2 / 12.6 & 46.9 / 41.1 & 69.2 / \textbf{65.5} \\

DR + DL + DD
& 80.9 / 65.3 & 50.8 / 41.6 & 62.1 / 47.0 & 22.2 / 18.8
& 65.7 / 59.4 & 44.4 / 41.0 & 46.5 / 39.3 & 28.7 / 25.5 \\

DR + DL + DD + Desc.
& \textbf{83.5 / 67.7} & \textbf{53.7 / 45.6} & \textbf{63.8 / 48.7} & 69.9 / \textbf{61.9}
& \textbf{67.8 / 61.9} & \textbf{48.0 / 44.6} & \textbf{47.5 / 41.5} & \textbf{70.3} / 65.0 \\

\bottomrule
\end{tabular}
\end{table*}

\begin{table*}[!t]
\caption{Correlation between prediction confidence and accuracy. FR and NR denote Full-Reference and No-Reference settings, respectively. SD and MD represent Single-Distortion and Multi-Distortion scenarios. Each cell follows the format of Accuracy (\%) / sample count, representing the diagnostic accuracy and the corresponding number of samples within that specific confidence interval.}
\label{tab:analysi_confidence}
\centering
\scriptsize
\setlength{\tabcolsep}{5pt}
\begin{tabular}{lccccccc}
\toprule
Settings
& $(0,0.75]$
& $(0.75,0.8]$
& $(0.8,0.85]$
& $(0.85,0.9]$
& $(0.9,0.95]$
& $(0.95,1]$
& Average \\

\midrule
FR-SD
& 31.0 / 113
& 30.0 / 10
& 47.4 / 38
& 60.0 / 90
& 80.9 / 178
& 99.9 / 27,571
& 99.2 / 28,000 \\

NR-SD
& 49.9 / 865
& 54.7 / 296
& 64.4 / 520
& 68.4 / 893
& 80.3 / 1,289
& 99.0 / 20,623
& 93.9 / 24,486 \\

FR-MD
& 65.9 / 446
& 71.8 / 610
& 78.6 / 1,439
& 88.8 / 4,013
& 97.3 / 12,949
& 99.3 / 8,543
& 94.7 / 28,000 \\

NR-MD
& 63.1 / 708
& 70.7 / 763
& 76.3 / 1,851
& 85.7 / 3,651
& 95.5 / 6,799
& 98.4 / 5,080
& 90.3 / 18,852 \\

\bottomrule
\end{tabular}
\end{table*}

\subsection{Analysis Experiments}
In this section, we conduct analysis experiments to verify the design rationality of AccIQA and analyze the factors contributing to its superior performance.

\textbf{Effectiveness of Dataset and Backbone.} We analyze the contributions of the FGIQA dataset and the multimodal backbone in~\cref{tab:analysi_backbone}.
As shown, existing holistic backbones inherently lack fine-grained localized diagnostic capabilities. After fine-tuning DepictQA on FGIQA dataset, DepictQA-FGIQA establishes a foundational capability for fine-grained quality assessment, achieving accuracies of 56.7 / 48.7, demonstrating that FGIQA can effectively equip a holistic IQA model with fundamental fine-grained diagnostic capabilities. However, its performance remains limited on more challenging tasks such as degradation detection, indicating that the backbone capacity becomes a critical bottleneck. This observation motivates us to replace DepictQA with the more capable Qwen3-VL backbone.

Meanwhile, vanilla Qwen3-VL exhibits limited fine-grained IQA capability without task-specific tuning. Once trained on FGIQA, its DD AP$_{50}$ increases to 63.8 / 48.7, outperforming DepictQA-FGIQA. These results demonstrate that both components are indispensable: FGIQA provides the task-specific supervision required to establish fine-grained diagnostic capabilities, while the stronger Qwen3-VL backbone supplies the fine-grained capacity needed to fully exploit such supervision, especially for complex diagnostic tasks.

\begin{table*}[!t]
\centering
\caption{
Manual verification of the degradation types predicted by LDD under the original fine-grained taxonomy and the Coarse-4 taxonomy. Strict type accuracy requires the predicted degradation to be valid without other prominent degradations (\textit{opt1}); inclusive type accuracy additionally accepts regions with coexisting degradations (\textit{opt1+opt2}); and degraded-region rate quantifies whether the selected bounding box covers any visible artifact (\textit{opt1+opt2+opt3}).
}
\label{tab:ldd_manual_label_verif}
\begin{tabular}{llccccc}
\toprule
Taxonomy & Task
& \#Samples
& Strict
& Inclusive
& Degraded
& Clean \\
\midrule
\multirow{4}{*}{Original}
& Denoise & 146 & 61.0 & 72.6 & 98.6 & 1.4 \\
& Deblur  & 150 & 70.7 & 88.7 & 99.3 & 0.7 \\
& SR      & 150 & 65.3 & 74.7 & 99.3 & 0.7 \\
& Overall & 446 & 65.7 & 78.7 & 99.1 & 0.9 \\
\midrule
\multirow{4}{*}{Coarse4}
& Denoise & 146 & 65.1 & 78.8 & 98.6 & 1.4 \\
& Deblur  & 150 & 77.3 & 91.3 & 99.3 & 0.7 \\
& SR      & 150 & 80.7 & 84.0 & 99.3 & 0.7 \\
& Overall & 446 & 74.4 & 84.8 & 99.1 & 0.9 \\
\bottomrule
\end{tabular}
\end{table*}

\begin{table*}[t]
\centering
\caption{
Human evaluation of PID-based box selection against alternative strategies.
For each comparison, annotators judge whether the unordered box set selected
by PID is better than, worse than, or comparable to that selected by the
opponent. \emph{Both Bad} indicates that neither box set provides representative
degradation evidence.
}
\label{tab:pid_selection}
\begin{tabular}{lccccc}
\toprule
Settings
& \#Pairs
& PID Win (\%) $\uparrow$
& PID Loss (\%) $\downarrow$
& Tie
& Both Bad $\downarrow$ \\
\midrule
Random Selection    & 65 & 70.8 & 15.4 & 13.8 & 0.0 \\
Confidence Only     & 63 & 68.3 & 12.7 & 19.0 & 0.0 \\
w/o Perception      & 60 & 73.3 & 15.0 & 11.7 & 0.0 \\
w/o Inertia         & 54 & 53.7 & 22.2 & 22.2 & 1.9 \\
w/o Deviation       & 58 & 72.4 & 10.3 & 17.2 & 0.0 \\
\bottomrule
\end{tabular}
\end{table*}

\begin{table}[!t]
\centering
\caption{Sensitivity analysis to the number of selected boxes in LDD under different Top-$K$ settings and dynamic relative-threshold selection. Experiments conducted on a balanced subset of 75 real restoration images, with 25 images from each task. Strict denotes regions with correct degradation types and no obvious coexisting degradations; Inclusive additionally allows coexisting degradations; and Degraded denotes regions containing visible degradations regardless of type correctness. Avg. Boxes reports the average number of selected regions per image.}
\label{tab:ldd_selection}
\footnotesize
\setlength{\tabcolsep}{3pt}
\renewcommand{\arraystretch}{1.05}
\begin{tabular}{lcccc}
\toprule
\textbf{Selection} & \textbf{Avg. Boxes} & \textbf{Strict} & \textbf{Inclusive} & \textbf{Degraded} \\
\midrule
Top-1         & 1.00 & 70.7 & 80.0 & 97.3 \\
Top-2         & 1.99 & 71.8 & 80.5 & 98.7 \\
Top-3         & 2.97 & 73.5 & 82.1 & 98.7 \\
Top-5         & 4.71 & 73.9 & 82.2 & 98.6 \\
PID threshold & 3.08 & 67.1 & 73.2 & 99.1 \\
\bottomrule
\end{tabular}
\end{table}

\textbf{Accountability of Pairwise Quality Judgments.} To investigate whether AccIQA has learned to associate perceptual preferences with the underlying localized degradations, we construct 200 controlled image pairs from test set of FGIQA-Syn. Specifically, given an image with one to three locally degraded regions, we obtain its higher-quality counterpart by either reducing the severity of one degradation (100 pairs) or removing it entirely (100 pairs), while keeping all other regions unchanged. We then evaluate whether models correctly identify the preferred image, localize the modified region ($\mathrm{IoU} \geq 0.5$), and attribute their preference to the corresponding degradation change, with the latter assessed by Qwen3.5-9B.

As shown in~\cref{tab:preference_evidence}, AccIQA consistently outperforms existing methods across all three metrics. To further examine the spatial verifiability of comparative judgments, we focus on image pairs for which both AccIQA and DepictQA-WR correctly predict the preference and provide valid comparative reasons. On the resulting 110 FR and 96 NR pairs, AccIQA achieves localization hit rates of 89.1\% and 89.6\%, respectively, compared with only 19.1\% and 11.5\% for DepictQA-WR. These results highlight the effectiveness of AccIQA in grounding perceptual preferences in spatially verifiable degradation evidence.

\textbf{Rationality of GCP Subtasks.} As shown in \cref{tab:gcp_task_ablation}, the full GCP achieves the most balanced performance across any evaluation dimensions. Removing all degradation-identification tasks causes a decline in DR, DL, and DD. More importantly, removing DR and DL sharply degrades recognition and localization while largely preserving DD, whereas removing DD reduces its mAP to nearly zero without substantially affecting DR and DL. Removing the description task similarly causes a drop in LMM scores, with only moderate degradation on identification metrics. These results confirm that subtasks provide distinct yet complementary supervision rather than redundant task formulations.

\textbf{Correlation between Confidence and Accuracy.} To examine the relationship between prediction confidence and the accuracy, we group predictions into different confidence intervals. As shown in~\cref{tab:analysi_confidence}, accuracy generally increases with confidence across all evaluation settings. In particular, predictions with confidence in (0.95,1] achieve accuracies ranging from 98.4\% to 99.9\%, indicating that high-confidence predictions are more reliable for degradation identification. It provides an empirical motivation for adopting a conservative confidence filter in LDD. The reliability of LDD-selected regions is separately evaluated in~\cref{tab:ldd_manual_label_verif,tab:pid_selection,tab:ldd_selection}.

\begin{table*}[!t]
\centering
\setlength{\tabcolsep}{7pt}
\renewcommand{\arraystretch}{1.08}
\caption{Downstream restoration results on 150 locally degraded images covering motion blur, Gaussian noise, and JPEG compression. PSNR/SSIM evaluate fidelity over the full image and annotated degraded regions, while MAE over non-degraded regions measures unintended modifications to originally clean content. ``Improved'' denotes the number and percentage of images with increased full-image PSNR. \textit{AccIQA Guidance} jointly predicts degradation types and regions to determine the corresponding restorer and spatial region, while \textit{GT Guidance} uses annotated types and regions.
}
\label{tab:guided_restoration}
\begin{tabular}{lcccc}
\toprule
\textbf{Strategy} &
\textbf{Full Image} &
\textbf{Deg. Region} &
\textbf{Non-deg. Region} &
\textbf{Improved} \\
\midrule

Input
& 34.37 / 0.962
& 26.14 / 0.781
& 0.000
& -- \\

Whole Image
& 33.39 / 0.937
& 30.52 / 0.899
& 3.069
& 78/150 (52.0\%) \\

Random Region
& 34.38 / 0.962
& 26.81 / 0.808
& 0.405
& 57/150 (38.0\%) \\

AccIQA Guidance
& 37.41 / 0.974
& 30.15 / 0.897
& 0.580
& 120/150 (80.0\%) \\

GT Guidance
& 39.71 / 0.986
& 31.48 / 0.918
& 0.000
& 145/150 (96.7\%) \\

\bottomrule
\end{tabular}
\end{table*}

\textbf{Accuracy of LDD-Predicted Degradation Types.}
To assess the reliability of predicted bounding-box, we manually label the degradation types predicted for 446 LDD-selected boxes from 150 FGIQA-Real images across denoising, deblurring, and super-resolution. Each prediction is assigned to one of four categories: \textit{opt1}: strictly correct, \textit{opt2}: correct but coexisting with other degradations, \textit{opt3}: incorrect category within a degraded region, and \textit{opt4}: clean region.

As shown in~\cref{tab:ldd_manual_label_verif}, under the original taxonomy, $65.7\%$ of predictions are strictly correct (\textit{opt1}), and $78.7\%$ correctly identify the target degradation (\textit{opt1}+\textit{opt2}). Crucially, $99.1\%$ of selected regions contain visible degradations (\textit{opt1}+\textit{opt2}+\textit{opt3}), with only $4$ boxes judged clean (\textit{opt4}). These results show that LDD reliably selects genuinely degraded regions, although fine-grained type prediction remains ambiguous when multiple artifacts overlap. Furthermore, mapping the predictions to the Coarse-4 taxonomy increases the overall strict correctness to $74.4\%$, indicating that broader degradation categories alleviate ambiguity among visually similar or coexisting artifacts.

\textbf{Spatial Representativeness of LDD Boxes.}
To verify whether PID selects more representative degradation region, we conduct a side-by-side human evaluation against alternative box selection strategies. As detailed in \cref{tab:pid_selection}, given a candidate pool, PID and an opposing baseline independently select three bounding boxes per image. Human annotators perform a blind assessment to judge whether the PID-selected set is superior (\textit{Win}), inferior (\textit{Loss}), or comparable (\textit{Tie}) in capturing dominant degradation cues, or if \textit{Both Bad}.

As shown in~\cref{tab:pid_selection}, PID consistently outperforms all competing strategies. Compared to \textit{Random Selection} and \textit{Confidence Only}, PID achieves dominant win rates of $70.8\%$ and $68.3\%$, respectively, confirming that raw LMM confidence alone is insufficient for spatial coverage. Furthermore, in component-wise ablation study, removing any individual component leads to a noticeable performance drop in win rate. These results demonstrate that the proposed PID components synergistically ensure selection stability, validating its ability to identify spatially representative degradation evidence.

\textbf{Sensitivity to the Number of Selected Boxes in LDD.}
We further examine the effect of the evidence budget $K$ and compare fixed Top-$K$ selection with a dynamic relative-threshold strategy based on PID scores. For a controlled comparison across selection strategies, we conduct this sensitivity analysis on a balanced subset of 75 images, with 25 images from each restoration task. Specifically, the dynamic strategy retains all regions satisfying $S_i \geq 0.92 \times \max_j S_j$. The coefficient $0.92$ is chosen to approximately match the average evidence budget of Top-3, resulting in 3.08 selected regions per image on average. As shown in~\cref{tab:ldd_selection}, the reliability metrics improve moderately as $K$ increases from 1 to 3, whereas further increasing $K$ to 5 yields negligible gains despite substantially more selected regions. The relative-threshold strategy selects a comparable number of regions to Top-3, but achieves notably lower strict and inclusive accuracy. These results support $K=3$ as a compact and reliable evidence budget for LDD.

\textbf{Application to Spatially Guided Restoration.}
To evaluate whether AccIQA provides actionable guidance for downstream restoration, we construct a controlled benchmark from clean GoPro frames, containing 150 locally degraded images with 50 cases each for motion blur, Gaussian noise ($\sigma=25$), and JPEG compression (quality factor 10).  Each degradation is restricted to one to three spatial regions while the remaining content is kept unchanged. Motion blur is derived from native blurred/clean GoPro pairs, whereas noise and compression are synthetically generated. We compare four restoration strategies. Specifically, \textit{Whole Image} applies the corresponding degradation-specific restorer to the entire image, while \textit{Random Region} applies the corresponding restorer to randomly placed regions matched to the GT boxes in number and size. \textit{AccIQA Guidance} jointly predicts the degradation type and affected regions to select the corresponding restorer and its spatial support. \textit{GT Guidance} uses the annotated degradation types and regions. We report PSNR/SSIM over the full image and degraded regions, MAE over non-degraded regions, and the percentage of images with improved full-image PSNR. As shown in~\cref{tab:guided_restoration},  AccIQA Guidance improves the full-image PSNR from 34.37 to 37.41~dB and improves 80.0\% of the test images, substantially outperforming whole-image and random-region restoration. These results demonstrate that AccIQA can provide effective type-aware spatial guidance for downstream image restoration.

\section{Conclusions}
In this paper, we present AccIQA, an accountable IQA framework for fine-grained restoration assessment, enabled by the Grounded Comparative Perception (GCP) paradigm and the Localized Degradation Discovery (LDD) strategy. GCP reconciles comparability and locality by anchoring single-image diagnosis and multi-image comparison in explicit degradation types and localized regions, while LDD employs the Perception-Inertia-Deviation (PID) framework to identify representative diagnostic regions from real restored images. To support model learning and real-world evaluation, we further construct the FGIQA dataset, consisting of FGIQA-Syn and FGIQA-Real. Extensive experiments on degradation identification, comparative assessment, and quality description demonstrate that AccIQA achieves strong alignment with human perception while providing fine-grained and spatially verifiable diagnostics for restoration analysis.

\backmatter

\begin{appendices}

\section{Training Details}
\label{Sec:app_training_details}
\subsection{Composition of Training Data}
AccIQA is trained on a mixture of conventional IQA datasets, the proposed FGIQA dataset, and general detailed-description data. Specifically, BAPPS, PIPAL, and KADID provide 431K pairwise quality comparison instances under both full-reference and no-reference settings, establishing the model's fundamental quality comparison capability. KADIS contributes 330K instances covering coarse-grained distortion perception and detailed quality analysis.
FGIQA introduces 832K fine-grained instances to equip the model with the capabilities defined by GCP, including degradation identification, localized quality description, quality rating, and evidence-grounded comparison. Following~\cite{depicqa_wild}, we further include 49K samples from DetailDescriptionLAMM to retain general detailed visual-description capability. To increase the exposure of detailed diagnostic responses during optimization, linguistic description data are assigned a sampling weight of 5, while DetailDescriptionLAMM is assigned a weight of 4. Consequently, the complete training mixture contains 1.6M raw instances and corresponds to 2.9M effective sampling units.

\subsection{Implementation Details of GCP-driven Perception Learning}
AccIQA is built upon Qwen3-VL-8B-Instruct and fine-tuned using LoRA. The low-rank adapters are inserted into the query, key, value, and output projection layers, with a rank of 64, a scaling factor of 32, and a dropout rate of 0.05. The model is trained for one epoch using AdamW with a learning rate of $2\times10^{-4}$, weight decay of $10^{-3}$, $\beta_1=0.9$, and $\beta_2=0.95$. We adopt a warmup-decay learning-rate schedule and clip the gradient norm to 1.0.
Training is conducted on six NVIDIA A6000 GPUs with a micro-batch size of 1 per GPU and 16-step gradient accumulation, resulting in an effective global batch size of 96. Training is performed in BF16 precision with DeepSpeed ZeRO Stage 1, CPU optimizer offloading, and activation checkpointing to reduce memory consumption. The maximum sequence length for the textual query and response is 512 tokens. During inference, greedy decoding is adopted by setting the temperature to 0, with the maximum response length set to 400 tokens.

\subsection{Implementation Details of LDD}
\label{sec:app_ldd}
\textbf{Patch-level Inference and Confidence Estimation.} For localized degradation discovery, each restored image is divided into overlapping patches of size $299\times224$ (width $\times$ height), with a 50\% overlap corresponding to horizontal and vertical strides of 150 and 112 pixels, respectively. Additional boundary-aligned patches are extracted to ensure complete spatial coverage. Images smaller than the patch size are padded by replicating boundary pixels. Each patch is processed by AccIQA for degradation detection, using the restored patch alone in the no-reference setting or together with its corresponding reference patch in the full-reference setting. Predicted bounding boxes are mapped from normalized patch coordinates in $[0,1000]$ to the original image coordinates. For confidence estimation, we compute the arithmetic mean of the probabilities assigned to the generated response tokens. All bounding boxes extracted from the same response share this confidence score, and candidates with $C_j\geq0.95$ are retained for subsequent processing.

\textbf{PID Score Computation.} The perceptual importance term incorporates the prediction confidence and local image entropy. Specifically, the entropy $E_j$ is computed from the 256-bin grayscale histogram of the restored region and normalized by the maximum 8-bit entropy of 8. For restoration inertia and target deviation, the regional difference is calculated as the mean absolute error. When the reference image is unavailable, the target deviation weight is set to one, and the restoration inertia weight remains neutral if the degraded input is unavailable.

\textbf{Candidate Aggregation and Region Selection.} To merge overlapping predictions from different patches, we first perform class-agnostic spatial merging with an IoU threshold of 0.85, processing candidates in descending order of their initial PID scores. Each merged proposal is represented by the smallest enclosing bounding box of its members, retaining their distinct degradation labels and the maximum original confidence score. The PID score is then recomputed over the merged region to account for its updated spatial extent. Subsequently, class-agnostic NMS is applied using the recomputed PID scores, with an IoU threshold of 0.5. The remaining proposals are sorted by their PID scores, and at most $K=3$ proposals are selected as the final localized evidence. Each selected proposal retains its predicted degradation types and bounding-box coordinates. For real-world analysis, the original fine-grained degradation labels are additionally mapped to four coarse categories, \textit{i.e.}, blur, noise, artifacts, and photometric, after region selection.

\begin{figure*}[t!]
  \vskip 0.2in
  \begin{center}
    \centerline{\includegraphics[width=\linewidth]{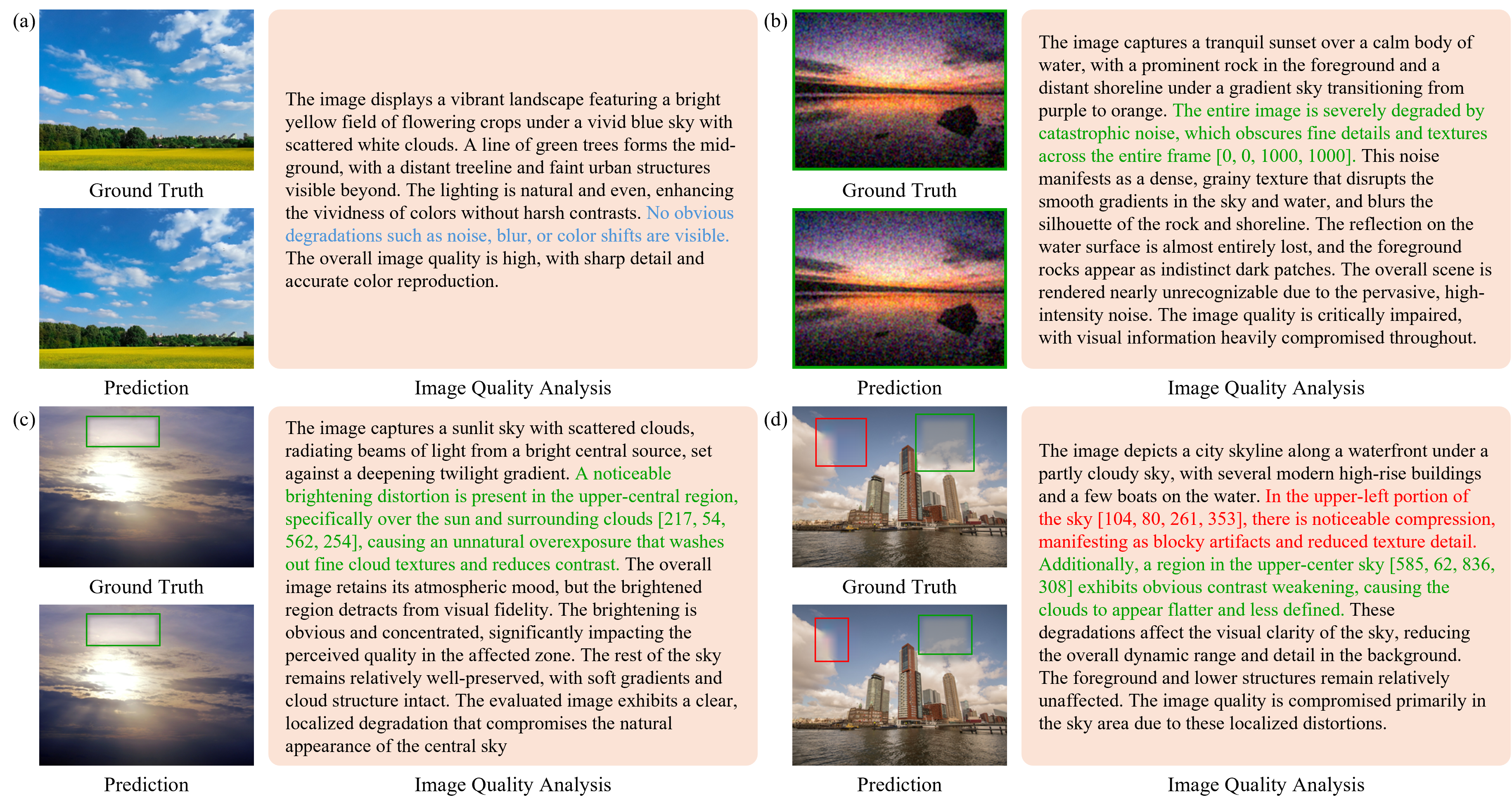}}
    \caption{
      Qualitative results of AccIQA on synthetic-degraded image evaluation. The figure demonstrates the model's fine-grained perception across four representative cases, including (a) high quality clean image; (b) global degradation; (c) single localized degradation; and (d) multiple localized degradations. By anchoring descriptive text to bounding boxes, AccIQA provides interpretable evidence of how these varied degradations affect visual quality.
    }
    \label{Fig:sup_si_visual}
  \end{center}
\end{figure*}

\section{Additional Qualitative Results}
\begin{figure*}[h]
  \vskip 0.2in
  \begin{center}
    \centerline{\includegraphics[width=\linewidth]{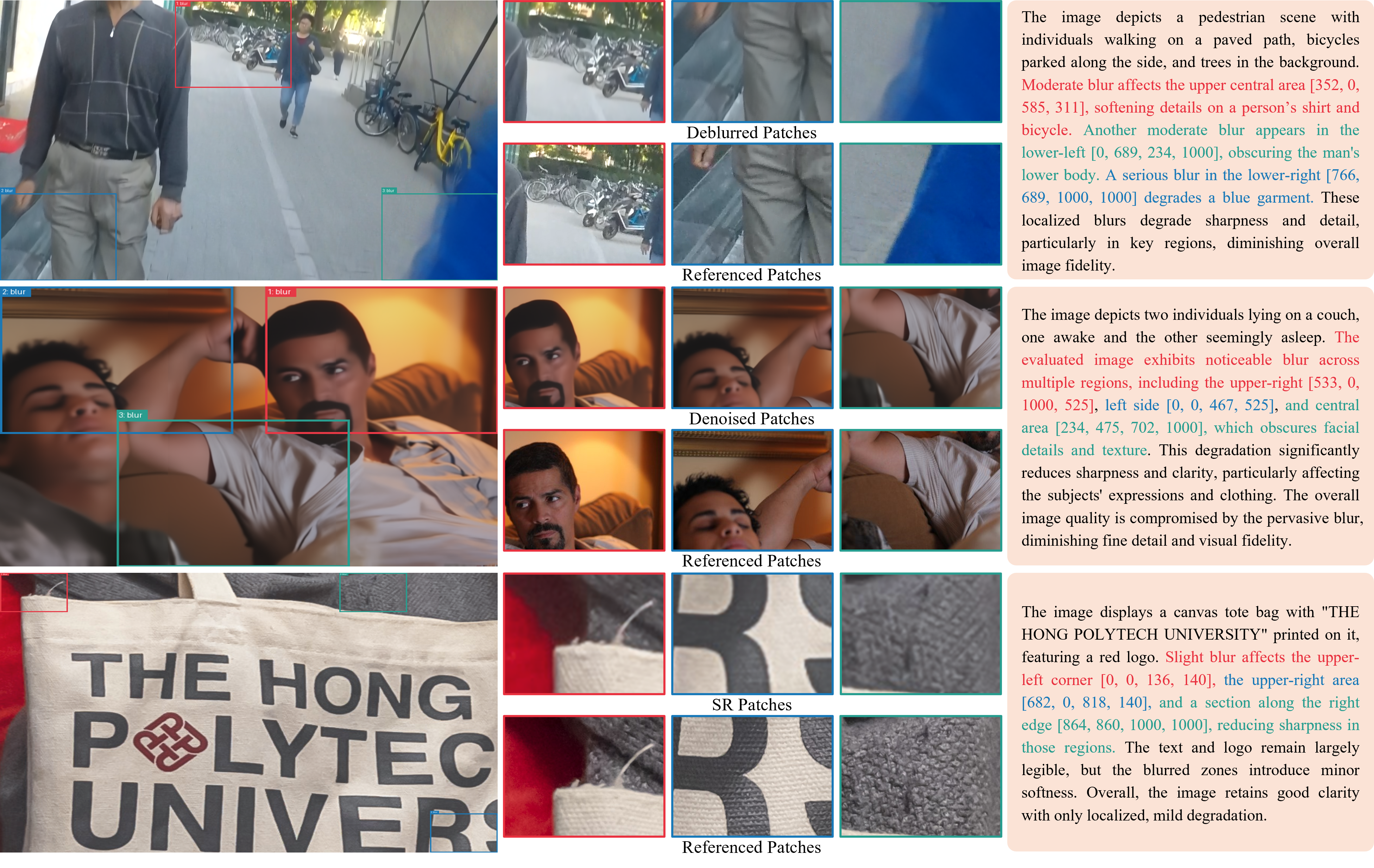}}
    \caption{
      Qualitative results of LDD on real-restored images across three restoration tasks. LDD consistently selects representative regions exhibiting visible residual degradations, providing localized evidence for real restoration assessment.
  }
    \label{Fig:sup_ldd_visual}
  \end{center}
\end{figure*}

The qualitative analysis in~\cref{Fig:sup_si_visual} further validates AccIQA's fine-grained perception capabilities in synthetic degradations. By evaluating perception ability ranging from (a) high quality scenes to (b) global degraded images, and localized (c) single- or (d) multi-degraded cases, AccIQA demonstrates robustness to diverse scenarios. Unlike traditional holistic scoring methods, AccIQA provides interpretable quality evidence by anchoring detailed textual descriptions to precise bounding box coordinates. For real-world restored images,~\cref{Fig:sup_ldd_visual} shows that LDD consistently selects representative patches exhibiting obvious deviations from the ground truth across multiple restoration tasks. These patches provide localized evidence for diagnosing residual degradations in restored outputs.

\section{Details of FGIQA Dataset}
\label{Sec:app_fgiqa}
\subsection{Composition of FGIQA Dataset}
\textbf{FGIQA-Syn.} This subset is constructed from 140,000 clean source images, which are split at the source-image level into 112,000 training images and 28,000 held-out test images without overlap, resulting in 832,000 instruction-response instances, as summarized in~\cref{tab:fgiqa_composition,tab:fgiqa_di_composition,tab:fgiqa_test_composition}.
For each degradation identification and instance rating task, every training source image contributes one FR and one NR instance, with identical SD/MD distributions across the two settings.
Degradation identification (DI) further comprises degradation recognition (DR), degradation localization (DL), and degradation detection (DD), whose detailed distributions are also reported in~\cref{tab:fgiqa_di_composition}.

All evaluation instances are constructed from the held-out source images. Both single- and multi-image degradation identification sets are balanced separately across FR/NR and SD/MD settings. The detailed test set composition is reported in~\cref{tab:fgiqa_composition,tab:fgiqa_test_composition}.

\textbf{FGIQA-Real.}
The overall composition of FGIQA-Real is detailed in the main paper. It collects restoration outputs across super-resolution, deblurring, and denoising tasks for real-world restoration assessment. Notably, ``Real'' refers to the fact that the evaluated images are actual outputs of image restoration models, rather than implying that all underlying degradations originate from real-world imaging processes.

\begin{table*}[t]
\centering
\setlength{\tabcolsep}{4pt}
\caption{
Task-level composition of the FGIQA-Syn training and test sets constructed from 140K clean source images. SD and MD denote single- and multi-distortion settings, respectively.
}
\label{tab:fgiqa_composition}
\begin{tabular}{lrrrrr}
\toprule
\multirow{2}{*}{\textbf{Task}} &
\multicolumn{2}{c}{\textbf{FR}} &
\multicolumn{2}{c}{\textbf{NR}} &
\multirow{2}{*}{\textbf{Total}} \\
\cmidrule(lr){2-3}
\cmidrule(lr){4-5}
& \textbf{SD} & \textbf{MD}
& \textbf{SD} & \textbf{MD} & \\
\midrule
\multicolumn{6}{l}{\textit{Composition of training set}} \\
\midrule
Single-image DI
& 84,000 & 28,000
& 84,000 & 28,000
& 224,000 \\

Multi-image DI
& 84,000 & 28,000
& 84,000 & 28,000
& 224,000 \\

Instance Rating
& 84,000 & 28,000
& 84,000 & 28,000
& 224,000 \\

Quality Description
& 30,000 & 10,000
& 30,000 & 10,000
& 80,000 \\

Comparison Analysis
& 30,000 & 10,000
& 30,000 & 10,000
& 80,000 \\
\midrule
\textbf{Total}
& \textbf{312,000}
& \textbf{104,000}
& \textbf{312,000}
& \textbf{104,000}
& \textbf{832,000} \\

\midrule
\multicolumn{6}{l}{\textit{Composition of test set}} \\
\midrule

Single-image DI
& 7,000 & 7,000
& 7,000 & 7,000
& 28,000 \\

Multi-image DI
& 6,986 & 7,014
& 7,014 & 6,986
& 28,000 \\

Quality Description
& 200 & 100
& 200 & 100
& 600 \\

Comparison Analysis
& 200 & 100
& 200 & 100
& 600 \\
\midrule
\textbf{Total}
& \textbf{14,386}
& \textbf{14,214}
& \textbf{14,414}
& \textbf{14,186}
& \textbf{57,200} \\
\bottomrule
\end{tabular}

\end{table*}

\begin{table*}[t]
\centering
\small
\setlength{\tabcolsep}{5pt}
\caption{
Sub-task composition of degradation identification under single- and multi-image settings. Entries under SD and MD are reported as FR/NR sample counts. The proportion is computed within the corresponding DI setting.
}
\label{tab:fgiqa_di_composition}
\begin{tabular}{llcccc}
\toprule
\textbf{Setting} & \textbf{Sub-task} & \textbf{SD (FR/NR)} & \textbf{MD (FR/NR)} & \textbf{Total} & \textbf{Prop.} \\
\midrule
\multirow{4}{*}{Single-image}
& Deg. Recognition  & 28,052 / 28,052 & 9,462 / 9,462 & 75,028  & 33.5\% \\
& Deg. Localization & 27,940 / 27,940 & 9,350 / 9,350 & 74,580  & 33.3\% \\
& Deg. Detection    & 28,008 / 28,008 & 9,188 / 9,188 & 74,392  & 33.2\% \\
& \textbf{Total}    & \textbf{84,000 / 84,000} & \textbf{28,000 / 28,000} & \textbf{224,000} & \textbf{100.0\%} \\
\midrule
\multirow{4}{*}{Multi-image}
& Deg. Recognition  & 21,078 / 21,078 & 6,922 / 6,922   & 56,000  & 25.0\% \\
& Deg. Localization & 20,917 / 20,917 & 7,083 / 7,083   & 56,000  & 25.0\% \\
& Deg. Detection    & 42,005 / 42,005 & 13,995 / 13,995 & 112,000 & 50.0\% \\
& \textbf{Total}    & \textbf{84,000 / 84,000} & \textbf{28,000 / 28,000} & \textbf{224,000} & \textbf{100.0\%} \\
\bottomrule
\end{tabular}
\end{table*}

\begin{table*}[t]
\centering
\small
\setlength{\tabcolsep}{4.5pt}
\caption{
Detailed composition of the degradation identification test set under single- and multi-image settings. The proportion is computed within the corresponding DI setting.
}
\label{tab:fgiqa_test_composition}
\begin{tabular}{llcccccc}
\toprule
\multirow{2}{*}{\textbf{Setting}} & \multirow{2}{*}{\textbf{Sub-task}} &
\multicolumn{2}{c}{\textbf{FR}} & \multicolumn{2}{c}{\textbf{NR}} &
\multirow{2}{*}{\textbf{Total}} & \multirow{2}{*}{\textbf{Prop.}} \\
\cmidrule(lr){3-4}\cmidrule(lr){5-6}
& & \textbf{SD} & \textbf{MD} & \textbf{SD} & \textbf{MD} & & \\
\midrule
\multirow{4}{*}{Single-image}
& Deg. Recognition  & 2,334 & 2,334 & 2,334 & 2,334 & 9,336  & 33.3\% \\
& Deg. Localization & 2,334 & 2,334 & 2,334 & 2,334 & 9,336  & 33.3\% \\
& Deg. Detection    & 2,332 & 2,332 & 2,332 & 2,332 & 9,328  & 33.3\% \\
& \textbf{Total}    & \textbf{7,000} & \textbf{7,000} & \textbf{7,000} & \textbf{7,000} & \textbf{28,000} & \textbf{100.0\%} \\
\midrule
\multirow{4}{*}{Multi-image}
& Deg. Recognition  & 2,324 & 2,370 & 2,343 & 2,297 & 9,334 & 33.3\% \\
& Deg. Localization & 2,384 & 2,268 & 2,283 & 2,398 & 9,333 & 33.3\% \\
& Deg. Detection    & 2,278 & 2,376 & 2,388 & 2,291 & 9,333 & 33.3\% \\
& \textbf{Total} & \textbf{6,986} & \textbf{7,014} & \textbf{7,014} & \textbf{6,986} & \textbf{28,000} & \textbf{100.0\%} \\
\bottomrule
\end{tabular}
\end{table*}

\subsection{Degradation Taxonomy}
\label{sec:app_degradation_taxonomy}
FGIQA adopts the degradation taxonomy of DepictQA-Wild~\cite{depicqa_wild}, comprising 12 super-categories and 35 sub-categories, as summarized in~\cref{tab:degradation_taxonomy}. The 12 super-categories serve as the degradation labels for GCP supervision, including degradation recognition, localization, and detection, while the 35 sub-categories correspond to diverse synthesis variants used to instantiate each degradation type.

For real-restored images, however, residual degradations are often less canonical than synthetic distortions, and visually similar or coexisting artifacts can make fine-grained type annotation ambiguous. We therefore further introduce \textit{Coarse4}, which groups the 12 super-categories into blur, noise, artifacts, and photometric. Coarse4 is used for robust annotation and verification of real-world LDD predictions, rather than replacing the original 12-category used for model training.

\begin{table*}[t]
\centering
\small
\setlength{\tabcolsep}{5pt}
\renewcommand{\arraystretch}{1.08}
\caption{Hierarchical degradation taxonomy used in FGIQA, consisting of 12 super-categories and 35 sub-categories following DepictQA-Wild. Coarse4 is further introduced for robust annotation of real-world degradations, whose fine-grained types are often ambiguous or non-canonical.}
\label{tab:degradation_taxonomy}
\begin{tabularx}{\textwidth}{
    p{0.12\textwidth}
    p{0.22\textwidth}
    X}
\toprule
\textbf{Coarse4} &
\textbf{Super-category} &
\textbf{Sub-category} \\
\midrule

Blur
& Blur
& Gaussian blur, motion blur, glass blur, lens blur, zoom blur, jitter blur \\
\midrule

Noise
& Noise
& Gaussian noise (RGB), Gaussian noise (YCbCr), speckle noise,
spatially correlated noise, Poisson noise, impulse noise \\
\midrule

\multirow{4}{*}{Artifacts}
& Compression
& JPEG, JPEG 2000 \\
& Over-sharpen
& Over-sharpening \\
& Pixelate
& Pixelation \\
& Quantize
& Histogram equalization, histogram median, OTSU quantization \\
\midrule

\multirow{6}{*}{Photometric}
& Brighten
& HSV shift, RGB shift, HSV gamma, RGB gamma \\
& Darken
& HSV shift, RGB shift, HSV gamma, RGB gamma \\
& Contrast Strengthen
& Scaling, stretching \\
& Contrast Weaken
& Scaling, stretching \\
& Saturate Strengthen
& HSV adjustment, YCbCr adjustment \\
& Saturate Weaken
& HSV adjustment, YCbCr adjustment \\
\bottomrule
\end{tabularx}
\end{table*}

\subsection{Construction Details of FGIQA Dataset}
Constructing a high-quality instruction-tuning dataset is pivotal for enabling LMMs to perform fine-grained IQA. Unlike general vision tasks, IQA requires the model to establish a precise mapping between low-level structural distortions and high-level perceptual evaluations. To this end, we follow the established $\{ \text{image, query, response} \}$ paradigm \cite{liu2023visual, lamm} and develop a systematic pipeline consisting of the following two stages:
i) \textbf{Prompt Construction}: We formulate a diverse pool of query templates to instantiate GCP-defined sub-tasks, complemented by strict output protocols to ensure consistency.
ii) \textbf{Ground-truth Annotation and Response Generation}: We transform the visual metadata into structured linguistic supervisions, providing the model with accurate targets.

\subsubsection{Prompt Construction}
For each GCP task, we construct a pool of semantically equivalent question templates to mitigate prompt bias. For single-image degradation identification, we design 10, 10, and 5 FR templates for DR, DL, and DD, respectively, and 20 NR templates for each subtask. For multi-image degradation identification, we use 15 templates per subtask under both settings. Instance rating uses 15 templates, while quality description and comparison analysis each use 20. Representative NR templates are provided in~\cref{tab:template_sdi,tab:template_mdi,tab:template_sdd,tab:template_mdd}.

To enable standardized and programmable evaluation, we further append task-specific instruction suffixes that specify the required output format. These suffixes are applied to 50\% of the training samples in DI to encourage formatting flexibility, while being mandatory during test-time inference to facilitate automated parsing. As shown in~\cref{tab:instruction_tails}, the output specifications are defined as follows:
\begin{itemize}
\item \emph{Degradation Recognition:} For single-image recognition, the model outputs detected degradation types as a comma-separated string, returning ``None'' if no degradation is present. For multi-image inputs, the output is a JSON object with keys ``Image\_A'' and ``Image\_B'', each mapping to a list of degradation types.
\item \emph{Degradation Localization:} The model returns a JSON list of bounding boxes $[x_1, y_1, x_2, y_2]$, where coordinates are normalized to $[0,1000]$. Global degradations are represented by the full-image coordinates $[0,0,1000,1000]$. In multi-image scenarios, bounding boxes are grouped under ``Image\_A'' and ``Image\_B'' keys.
\item \emph{Degradation Detection:} For tasks requiring both recognition and localization, the model outputs a structured JSON list of objects, where each object contains a ``type'' field (degradation category) and a ``bbox'' field (bounding box coordinates).
\end{itemize}

\subsubsection{Ground-truth Annotation and Response Generation}
As detailed above, each generated image is associated with structured metadata detailing distortion categories, severity levels, and spatial locations. These metadata are used to automatically construct ground-truth responses for different instruction-following tasks.

\textbf{Degradation Identification.}
Ground-truth responses are directly generated from the distortion metadata and the corresponding prompt templates. Specifically, recorded super-category labels and bounding boxes are mapped into the predefined structured output formats (\textit{e.g.}, comma-separated labels or JSON objects). This precise mapping ensures that the generated supervision strictly aligns with the synthesized distortions.

\textbf{Pairwise Preference Generation.} For instance rating, we construct quality-ordered image pairs by controlling the degradation configurations of the same source image. Given a degraded image, we generate a less-degraded counterpart through one of three operations: (i) removing a degraded region, (ii) reducing the severity level of a degradation, or (iii) shrinking its affected spatial area. These operations preserve the underlying image content while introducing controlled differences in degradation strength or spatial coverage. We assign the less-degraded image as the preferred one, under the assumption that reducing the number, severity, or extent of degradations improves perceptual quality. This procedure enables automatic preference annotation without human intervention. The degradation metadata of both images are also retained to support multi-image degradation identification and comparison analysis.

\textbf{Degradation Description and Comparison Analysis.}
For description-based tasks, responses are generated using Qwen3-VL-32B-Instruct. The model is prompted with the distortion metadata together with task-specific instructions to produce concise expert-style assessments. The prompt enforces a three-part structure: (1) a brief description of the primary visual content, (2) an analysis of the degradations and their perceptual impacts, and (3) a summary conclusion of the overall quality. During analysis, the model is instructed to specify spatial locations using natural language descriptions, optionally accompanied by bounding-box coordinates. For multi-image comparison, the model is provided with the clean reference, Image A, and Image B in a fixed order to generate the descriptive label. The prompt separately specifies the distortion metadata of Images A and B, including the distortion type, severity, and bounding box of each affected region. The model first describes the shared visual content, then analyzes the localized quality defects of both images, and finally compares their overall visual quality to determine the better image. When available, the preference label is provided as a soft hint, while the model is explicitly instructed to disregard it when inconsistent with the visual evidence.

To ensure consistency with the ground-truth annotations, we implement a verification mechanism during response generation. If a generated description omits any distortion region specified in the metadata, the model is prompted to regenerate the response until all required regions are covered. This verification ensures that every synthesized distortion is explicitly reflected in the final textual supervision while maintaining natural and fluent descriptions.

\begin{table*}[!t]
\centering
\scriptsize
\setlength{\tabcolsep}{3pt}
\renewcommand{\arraystretch}{1.0}
\caption{Question and answer pool of the single-image degradation identification task. Due to space constraints, only three representative templates are presented for each subtask.}
\label{tab:template_sdi}
\begin{tabularx}{\textwidth}{cX}
\toprule
\# & Degradation Recognition Question / Answer Templates \\
\midrule

1 &
\textbf{Q:} What degradations can you find in this image? \\
& \textbf{A0:} No degradation is detected in the image. \\
& \textbf{A1:} \{\} is present in the image. \\
& \textbf{A2:} \{\} and \{\} are present in the image. \\
& \textbf{A3:} \{\}, \{\}, and \{\} are present in the image. \\
& \textbf{A4:} The image is affected by multiple degradations, including \{\}. \\

\midrule

2 &
\textbf{Q:} Please describe the visible quality problems in this image. \\
& \textbf{A0:} There are no visible quality problems in this image. \\
& \textbf{A1:} The image shows \{\}. \\
& \textbf{A2:} The image shows \{\} and \{\}. \\
& \textbf{A3:} The image shows \{\}, \{\}, and \{\}. \\
& \textbf{A4:} Multiple quality problems affect the image, including \{\}. \\

\midrule

3 &
\textbf{Q:} Which degradation affects the overall image quality? \\
& \textbf{A0:} No degradation affects the overall image quality. \\
& \textbf{A1:} \{\} affects the overall image quality. \\
& \textbf{A2:} \{\} and \{\} affect the overall image quality. \\
& \textbf{A3:} \{\}, \{\}, and \{\} affect the overall image quality. \\
& \textbf{A4:} Several degradations affect the overall image quality, such as \{\}. \\

\midrule
\# & Degradation Localization Question / Answer Templates \\
\midrule
1 &
\textbf{Q:} Where is the \{\} located in the image? \\
& \textbf{A0:} No \{\} is visible in the image. \\
& \textbf{A1:} The \{\} is located at [x1,y1,x2,y2]. \\

\midrule

2 &
\textbf{Q:} Which region of the image contains the \{\}? \\
& \textbf{A0:} The image contains no \{\}. \\
& \textbf{A1:} The \{\}  appears in the region [x1,y1,x2,y2]. \\

\midrule
3 &
\textbf{Q:} Locate the area affected by \{\}. \\
& \textbf{A0:} There is no visible \{\} in this image. \\
& \textbf{A1:} \{\} is located around [x1,y1,x2,y2]. \\

\midrule
\# & Degradation Detection Question / Answer Templates \\
\midrule
1 &
\textbf{Q:} What degradations can you observe in the image, and where do they appear? \\
& \textbf{A0:} No degradation is observed in the image. \\
& \textbf{A1:} The image shows \{\} in \{\}. \\
& \textbf{A2:} The image shows \{\} in \{\}, and \{\} in \{\}. \\
& \textbf{A3:} The image shows \{\} in \{\}, \{\} in \{\}, and \{\} in \{\}. \\
& \textbf{A4:} Multiple degradations can be observed in the image, including: \{\}. \\

\midrule

2 &
\textbf{Q:} Identify the visible distortions in the image and specify their locations using coordinates [x1, y1, x2, y2]. \\
& \textbf{A0:} There are no visible distortions in the image. \\
& \textbf{A1:} \{\} is observed in \{\}. \\
& \textbf{A2:} \{\} is seen in \{\}, and \{\} in \{\}. \\
& \textbf{A3:} \{\} is seen in \{\}, \{\} in \{\}, and \{\} in \{\}. \\
& \textbf{A4:} Several degradations can be identified in the image, such as: \{\}. \\

\midrule

3 &
\textbf{Q:} Describe the degradations visible in the image, including their positions. \\
& \textbf{A0:} No degradations are visible in the image. \\
& \textbf{A1:} Visible degradation: \{\} in \{\}. \\
& \textbf{A2:} Visible degradations: \{\} in \{\}, and \{\} in \{\}. \\
& \textbf{A3:} Visible degradations: \{\} in \{\}, \{\} in \{\}, and \{\} in \{\}. \\
& \textbf{A4:} The image displays several visible degradations distributed in various regions, including: \{\}. \\

\bottomrule
\end{tabularx}
\normalsize
\end{table*}

\begin{table*}[t]
\centering
\scriptsize
\setlength{\tabcolsep}{3pt}
\renewcommand{\arraystretch}{1.0}
\caption{Question and answer pool for multi-image quality comparison tasks. Due to space constraints, only three representative templates are presented for each subtask.}
\label{tab:template_mdi}
\begin{tabularx}{\textwidth}{cX}
\toprule
\# & Pairwise Degradation Recognition (DR) Templates \\
\midrule
1 &
\textbf{Q:} What types of quality degradations are present in Image A and Image B? \\
& \textbf{A0:} No quality degradations are present in either Image A or Image B. \\
& \textbf{A1:} No quality degradations are present in Image A, while the following degradations are present in Image B: \{\}. \\
& \textbf{A2:} No quality degradations are present in Image B, while the following degradations are present in Image A: \{\}. \\
& \textbf{A3:} The following quality degradations are present in both Image A and Image B: \{\}. \\

\midrule
2 &
\textbf{Q:} Please describe the visible quality problems in Image A and Image B. \\
& \textbf{A0:} There are no visible quality problems in either Image A or Image B. \\
& \textbf{A1:} There are no visible quality problems in Image A, while Image B shows the following quality problems: \{\}. \\
& \textbf{A2:} There are no visible quality problems in Image B, while Image A shows the following quality problems: \{\}. \\
& \textbf{A3:} Both Image A and Image B show the following quality problems: \{\}. \\

\midrule
3 &
\textbf{Q:} Can you identify the types of visual degradations affecting Image A and Image B? \\
& \textbf{A0:} Neither Image A nor Image B is affected by noticeable visual degradations. \\
& \textbf{A1:} Image A is not affected by noticeable degradations, while Image B is affected by the following: \{\}. \\
& \textbf{A2:} Image B is not affected by noticeable degradations, while Image A is affected by the following: \{\}. \\
& \textbf{A3:} Both Image A and Image B are affected by the following visual degradations: \{\}. \\

\midrule
\# & Pairwise Degradation Localization (DL) Templates \\
\midrule
1 &
\textbf{Q:} Where is the \{\} located in Image A and Image B? \\
& \textbf{A0:} The \{\} is not observed in Image A or Image B. \\
& \textbf{A1:} The \{\} is not observed in Image A, but is located in Image B at \{\}. \\
& \textbf{A2:} The \{\} is located in Image A at \{\}, but is not observed in Image B. \\
& \textbf{A3:} The \{\} is located in Image A at \{\}, and in Image B at \{\}. \\

\midrule
2 &
\textbf{Q:} Please locate the region affected by the \{\} in Image A and Image B. \\
& \textbf{A0:} No region affected by the \{\} is found in Image A or Image B. \\
& \textbf{A1:} No affected region is found in Image A, while Image B contains affected regions at \{\}. \\
& \textbf{A2:} Affected regions are found in Image A at \{\}, while no affected region is found in Image B. \\
& \textbf{A3:} Affected regions are found in Image A at \{\}, and in Image B at \{\}. \\

\midrule
3 &
\textbf{Q:} Can you identify the location of the \{\} in Image A and Image B? \\
& \textbf{A0:} I do not find the \{\} in either Image A or Image B. \\
& \textbf{A1:} I do not find the \{\} in Image A, but I find it in Image B at \{\}. \\
& \textbf{A2:} I find the \{\} in Image A at \{\}, but not in Image B. \\
& \textbf{A3:} I find the \{\} in Image A at \{\}, and also in Image B at \{\}. \\

\midrule
\# & Pairwise Degradation Detection Templates \\
\midrule
1 &
\textbf{Q:} What degradations do you see in Image A and Image B? \\
& \textbf{A0:} I do not see any noticeable degradations in either image. \\
& \textbf{A1:} Image A appears visually clean, while I observe the following degradations in Image B: \{\}. \\
& \textbf{A2:} Image B appears visually clean, while I observe the following degradations in Image A: \{\}. \\
& \textbf{A3:} I observe the following degradations in both images: \{\}. \\

\midrule
2 &
\textbf{Q:} Can you check both images and list the visible degradations along with their locations? \\
& \textbf{A0:} I do not find any visible degradations in either image. \\
& \textbf{A1:} Image A does not show visible degradations, while Image B contains the following issues: \{\}. \\
& \textbf{A2:} Image B does not show visible degradations, while Image A contains the following issues: \{\}. \\
& \textbf{A3:} I find visible degradations in both Image A and Image B as follows: \{\}. \\

\midrule
3 &
\textbf{Q:} Can you summarize the degradations present in each image? \\
& \textbf{A0:} There are no noticeable degradations present in either image. \\
& \textbf{A1:} Image A does not show noticeable degradations, while Image B contains the following: \{\}. \\
& \textbf{A2:} Image B does not show noticeable degradations, while Image A contains the following: \{\}. \\
& \textbf{A3:} Both Image A and Image B contain the following degradations: \{\}. \\

\bottomrule
\end{tabularx}
\normalsize
\end{table*}

\begin{table*}[t]
\centering
\small
\setlength{\tabcolsep}{3pt}
\caption{Question pool for image quality description tasks.}
\label{tab:template_sdd}
\renewcommand{\arraystretch}{1.0}
\begin{tabularx}{\textwidth}{cX}
\toprule
\# & Image Quality Description Question Templates \\
\midrule
1 & \textbf{Q:} Can you assess the quality of this image? \\
2 & \textbf{Q:} What do you think about the image's overall quality? \\
3 & \textbf{Q:} Could you analyze the quality of this picture? \\
4 & \textbf{Q:} How would you describe the quality of this image? \\
5 & \textbf{Q:} Please assess the visual quality of the image. \\
6 & \textbf{Q:} What stands out to you about the image quality? \\
7 & \textbf{Q:} Evaluate the quality of the image and provide a comprehensive explanation. \\
8 & \textbf{Q:} Assess the image's quality from a professional standpoint? \\
9 & \textbf{Q:} How does the image perform in terms of clarity and detail? \\
10 & \textbf{Q:} Please give me your detailed assessment of this image's quality. \\
11 & \textbf{Q:} What is your evaluation of this picture's visual quality? \\
12 & \textbf{Q:} How about the overall quality of the image, and why? \\
13 & \textbf{Q:} Could you comment on the visual quality of this image? \\
14 & \textbf{Q:} How would you rate the visual quality of this image? \\
15 & \textbf{Q:} What factors affect the image's quality based on what you see? \\
16 & \textbf{Q:} Please analyze any visual quality problems in the image. \\
17 & \textbf{Q:} What's your opinion on the image quality? \\
18 & \textbf{Q:} How does the image look in terms of visual quality? \\
19 & \textbf{Q:} Evaluate the image quality and explain your reasoning. \\
20 & \textbf{Q:} How do you judge the quality of this image? \\
\bottomrule
\end{tabularx}
\end{table*}

\begin{table*}[t]
\centering
\small
\setlength{\tabcolsep}{3pt}
\caption{Question pool for image quality comparison analysis tasks.}
\label{tab:template_mdd}
\renewcommand{\arraystretch}{1.0}
\begin{tabularx}{\textwidth}{cX}
\toprule
\# & Image Quality Comparison Analysis Question Templates \\
\midrule
1 & \textbf{Q:} Compare the quality of Image A and Image B in detail and explain your reasoning. \\
2 & \textbf{Q:} Assess both images and discuss the differences in their visual quality. \\
3 & \textbf{Q:} Analyze Image A and Image B and explain which one has better quality and why. \\
4 & \textbf{Q:} Evaluate the two images and elaborate on their strengths and weaknesses. \\
5 & \textbf{Q:} Compare Image A with Image B and provide a detailed explanation of your judgment. \\
6 & \textbf{Q:} Compare the visual quality between given images and explain the factors behind your choice. \\
7 & \textbf{Q:} Analyze the differences between Image A and Image B and explain which one performs better. \\
8 & \textbf{Q:} Evaluate both images and explain your conclusions about their overall visual quality. \\
9 & \textbf{Q:} Compare Image A and Image B and discuss which one offers better visual quality and why. \\
10 & \textbf{Q:} Provide a detailed comparison of the visual quality of Image A and Image B. \\
11 & \textbf{Q:} Assess the two images carefully and explain the key factors that affect their quality. \\
12 & \textbf{Q:} Evaluate Image A and Image B side by side and describe which one looks better and why. \\
13 & \textbf{Q:} Analyze both images thoroughly and explain the visual differences that matter most. \\
14 & \textbf{Q:} Compare Image A with Image B and discuss how their visual quality differs. \\
15 & \textbf{Q:} Assess the overall appearance of both images and explain which qualities stand out. \\
16 & \textbf{Q:} Evaluate Image A and Image B, focusing on clarity and detail, and explain your decision. \\
17 & \textbf{Q:} Compare the visual characteristics of the two images and discuss which one is superior. \\
18 & \textbf{Q:} Analyze Image A and Image B and explain the factors that influence your quality judgment. \\
19 & \textbf{Q:} Evaluate both images comprehensively and discuss the most important differences in their quality. \\
20 & \textbf{Q:} Compare the visual performance of Image A and Image B and explain which one you think is better. \\
\bottomrule
\end{tabularx}
\end{table*}

\begin{table}[t]
\centering
\small
\caption{Task-specific instruction suffixes for degradation identification under single- and multi-image settings, ensuring structured output formatting.}
\label{tab:instruction_tails}
{\renewcommand{\tabularxcolumn}[1]{m{#1}}
\begin{tabularx}{\textwidth}{c c X}
\toprule
Task Type & Settings & Instruction Suffix \\
\midrule

\multirow[c]{5}{*}{Recognition}
& Single-Image
& Output all degradation types detected in the image, separated by commas.
If no degradation is present, answer \texttt{None}.
Do not include explanations or commentary. \\
\cmidrule(lr){2-3}

& Multi-Image
& Output the results in a valid JSON object with two keys:
\texttt{\symbol{34}image\_A\symbol{34}} and
\texttt{\symbol{34}image\_B\symbol{34}}.
Each key maps to a JSON list of degradation types detected in the corresponding image.
Each degradation type should be a string.
If no degradation is detected in an image, return an empty list \texttt{[]}.
Return JSON only, without explanations or extra text. \\
\midrule

\multirow[c]{6}{*}{Localization}
& Single-Image
& Output a JSON list of bounding boxes where the specified degradation occurs.
Each bounding box must be an array \texttt{[x1, y1, x2, y2]} using normalized coordinates in \texttt{[0, 1000]}.
Use \texttt{[0, 0, 1000, 1000]} to indicate that the degradation affects the whole image.
If a degradation appears in multiple locations, list them all in the same list and separate them by commas.
Return an empty list \texttt{[]} if the degradation is not present.
Examples: \texttt{[[251, 85, 629, 344]]}, \texttt{[[251, 85, 629, 344], [813, 98, 983, 388]]}, or \texttt{[]}. \\
\cmidrule(lr){2-3}

& Multi-Image
& Output the results in a valid JSON object with two keys:
\texttt{\symbol{34}image\_A\symbol{34}} and
\texttt{\symbol{34}image\_B\symbol{34}}.
Each key maps to a JSON list of bounding boxes indicating where the specified degradation appears in the corresponding image.
Each bounding box must be an array \texttt{[x1, y1, x2, y2]} with coordinates normalized to \texttt{[0, 1000]}.
Use \texttt{[0, 0, 1000, 1000]} to indicate that the degradation affects the whole image.
If the degradation is not present in an image, return an empty list \texttt{[]}.
Return JSON only, without explanations or extra text. \\
\midrule

\multirow[c]{6}{*}{Detection}
& Single-Image
& Output the results in a valid JSON list.
Each item in the list should be an object with keys
\texttt{\symbol{34}type\symbol{34}} (string) and
\texttt{\symbol{34}bbox\symbol{34}}
(an array \texttt{[x1, y1, x2, y2]} with coordinates normalized to \texttt{[0, 1000]}).
For global degradations, use the full-image coordinates \texttt{[0, 0, 1000, 1000]}.
If no degradation is detected, output an empty array \texttt{[]}.
Example:
\texttt{[\{\symbol{34}type\symbol{34}: \symbol{34}blur\symbol{34}, \symbol{34}bbox\symbol{34}: [0, 0, 1000, 1000]\}, \{\symbol{34}type\symbol{34}: \symbol{34}noise\symbol{34}, \symbol{34}bbox\symbol{34}: [10, 20, 50, 60]\}]}.
Return JSON only, without explanations or extra text. \\
\cmidrule(lr){2-3}

& Multi-Image
& Output the results in a valid JSON object with two keys:
\texttt{\symbol{34}image\_A\symbol{34}} and
\texttt{\symbol{34}image\_B\symbol{34}}.
Each key maps to a JSON list of detected degradations for the corresponding image.
Each degradation must be an object with keys
\texttt{\symbol{34}type\symbol{34}} (string) and
\texttt{\symbol{34}bbox\symbol{34}}
(an array \texttt{[x1, y1, x2, y2]} with coordinates normalized to \texttt{[0, 1000]}).
Use \texttt{[0, 0, 1000, 1000]} to indicate a global degradation affecting the whole image.
If no degradation is detected in an image, return an empty list \texttt{[]}.
Return JSON only, without explanations or extra text. \\
\bottomrule
\end{tabularx}}
\end{table}
\clearpage
\end{appendices}

\bibliography{sn-bibliography}

\end{document}